\documentclass[conference]{IEEEtran}
\IEEEoverridecommandlockouts
\usepackage[table]{xcolor}
\usepackage{amsfonts}
\usepackage{cite,graphicx,amsmath,amsthm}
\usepackage{fancyhdr}
\usepackage{dsfont}
\usepackage{array,color}
\usepackage{bm}
\usepackage{float}
\usepackage{algpseudocode}
\usepackage{multirow}
\usepackage{booktabs}
\usepackage{makecell}
\usepackage[draft,bookmarks=false]{hyperref}
\usepackage{graphicx}
\usepackage{pifont}
\usepackage{amsmath,amssymb, graphicx, epstopdf,cite,enumerate,booktabs, setspace, float,stfloats,bm, multirow, lscape, caption, subcaption, graphbox, soul, color, xcolor, hyperref}
\usepackage{diagbox}
\hypersetup{hidelinks}
\usepackage{cite, amsmath,amssymb, bm}
\usepackage{bbding}
\usepackage{amsthm}
\usepackage[normalem]{ulem}
\usepackage[linesnumbered,ruled]{algorithm2e}

\allowdisplaybreaks[4]

\newtheorem{lemma}{Lemma}

\newtheorem{proposition}{Proposition}

\newtheorem{corollary}{Corollary}

\newtheorem{property}{Property}

\newtheorem{remark}{Remark}

\newtheorem{claim}{Claim}

\title{Autonomous Data Gathering\\with Radio Occupancy Planner}

\author{Yujie Wan\IEEEauthorrefmark{1}\IEEEauthorrefmark{2}\IEEEauthorrefmark{3}, 
        Jiahui He\IEEEauthorrefmark{1}\IEEEauthorrefmark{2}\IEEEauthorrefmark{3},
        Guoliang Li\IEEEauthorrefmark{4}, 
        Chengyang Li\IEEEauthorrefmark{5}, 
        Ruihua Han\IEEEauthorrefmark{5}, \\
        Shuai Wang\IEEEauthorrefmark{3}, 
        Kejiang Ye\IEEEauthorrefmark{3}, 
        and Chengzhong Xu\IEEEauthorrefmark{4}, \emph{Fellow, IEEE}
\thanks{

\IEEEauthorrefmark{1} Southern University of Science and Technology, Shenzhen, China. 

\IEEEauthorrefmark{2} Shenzhen University of Advanced Technology, Shenzhen, China. 

\IEEEauthorrefmark{3} Shenzhen Institutes of Advanced Technology, Chinese Academy of Sciences, Shenzhen, China. 

\IEEEauthorrefmark{4} IOTSC, Department of Computer and Information Science, University of Macau, Macau SAR, China. 

\IEEEauthorrefmark{5} The University of Hong Kong, Hong Kong SAR, China. 

Yujie Wan and Jiahui He contribute equally.

Corresponding author: Shuai Wang (s.wang@siat.ac.cn).
} 
}

\begin{document}

\maketitle

\begin{abstract}
Autonomous data gathering (ADG) aims to navigate a robot to harvest data from remote sensors. 
Existing ADG methods fail in handling obstacle-rich environments due to a lack of efficient tightly-coupled optimization over complex radio and occupancy conditions.
To fill the gap, we propose Radio Occupancy Planner (ROP), which leverages two layers of maps (i.e., radio and occupancy layers), to enable accurate data-amount and mobility-time estimation.
This leads to a \emph{co-space} optimization framework that unifies radio contributions and occupancy costs for robot trajectory designs.
To conduct high dimensional search over electromagnetic and physical co-spaces, we propose a memory-augmented graph optimization (MGO) algorithm, which evolves anchor sets by large language model inference over historical solver memories.
This allows us to convert the original large problem into a sequence of small problems with robot routing on evolving graph. 
Extensive simulations experiments confirm the superiority of ROP over extensive benchmark schemes. 
\end{abstract}

\begin{IEEEkeywords}
Autonomous data gathering, dual-layer maps, task-oriented optimization, memory augmentation.
\end{IEEEkeywords}

\section{Introduction}\label{sec:intro}

Autonomous data gathering (ADG) is a task that gathers data from sensors using a mobile robot. Adopting this technology, the robot could improve the communication quality by approaching devices \cite{licea2024robotics}. 
For ADG tasks, a fundamental objective is to ensure desired amount of data harvested from each sensor \cite{wang2019backscatter}. 
Therefore, ADG inherently relies on radio propagation models for data amount estimation \cite{clark2022propem}.

Conventional ADG solutions simplify radio propagation to fixed-coverage \cite{li2023edge}, or distance-based models \cite{wang2019backscatter,guo2021uav,Xia2025WSN}. These models break down in occlusion-rich environments with non-line-of-sight (NLoS) signal propagation \cite{clark2022propem}. 
Recently, radio mapping technologies emerge, which model NLoS radio propagations (e.g., shadowing, reflection, diffraction, blockage) and complex electromagnetic interactions \cite{levie2021radiounet,2023coverage,Luo2025FERMIFR}, opening up new opportunities for ADG in radio-complex scenarios. 
Yet, how to integrate radio mapping into ADG for a unified \emph{task-oriented} solution framework
is still underexplored. 
This is nontrivial since the problem is a co-space optimization involving spatial-temporal trajectory planning across electromagnetic and physical spaces, which is fundamentally different from existing task-oriented communications \cite{wen2023task,li2026memory2}.

Existing approaches 
\cite{2024optimaltrajectory,2021Radiomap,hu2025radiomapenabled3dtrajectory,Neupan,zhang2020optimization,Wu2024VoroNav,ji2024robotic,Luo2025FERMIFR,diller2025communication,2025jointtrajectory} lack tightly-coupled optimization frameworks over complex radio and occupancy conditions.
In particular, existing radio-centric approaches \cite{2024optimaltrajectory,2021Radiomap,hu2025radiomapenabled3dtrajectory} mainly focus on calculating a communication-friendly trajectory without consideration of robot execution uncertainties. 
However, robot collision avoidance, which depends on spatial occupancy maps, also costs time. 
Adopting such collision-ignored trajectories for robot control often results in discrepancies between the intended path and robot’s actual environments.
On the other hand, existing occupancy-centric approaches \cite{Neupan,zhang2020optimization,Wu2024VoroNav,ji2024robotic}  often focus on how to generate collision-free trajectories from the current position to the goal, which ignore or simplify radio environments and communication requirements. 
While emerging approaches \cite{Luo2025FERMIFR,diller2025communication,2025jointtrajectory} integrates radio and occupancy information, they fail in providing a real-time end-to-end solution to the ADG problem.
They often compromise solution qualities for easier computation using separate task and motion planning, e.g., first addressing the transitions among different radio zones and then the collision issues \cite{Luo2025FERMIFR,diller2025communication,2025jointtrajectory}. 
However, simplifying the interdependency between radio and occupancy spaces leads to degraded performance in obstacle-rich environments. 

To fill the gap, we propose radio occupancy planner (ROP), a co-space optimization framework that unifies radio contributions and occupancy costs for directly generating robot behaviors (i.e., gathering or moving) and robot trajectories (i.e., states and
actions). The method leverages dual layers of maps, to enable accurate data-amount and mobility-time estimation. 
While maintaining the end-to-end task motion planning structure, this formulation inevitably results in high-dimensional search problem.
To tackle this challenge, ROP adopts a memory-augmented graph optimization (MGO) method, which iterates between anchor generation and task evaluation.
Particularly, MGO introduces an large language model (LLM) adaptor that adjusts anchor-generation hyper-parameters (i.e., radio thresholding and anchor spacing) based on the feedback of task solvers, yielding evolving anchor sets during the iteration, thereby adapting solutions to obstacle- and radio-heterogeneous environments.
We evaluate ROP with MGO in the robot platform IRSIM. Results show that the proposed scheme significantly reduces the ADG task completion time compared to extensive benchmarks.
The solution represents the right balance between spending time on collision avoidance versus on data gathering.
Through ablation studies, we confirm the indispensability of MGO in accelerating and enhancing the co-space optimization.

The remainder of this paper is organized as follows.
Section II states the ADG problem. 
Section III presents the ROP method.
Subsequently, Section~IV presents the simulation results.
Finally, Section~V concludes this work.

Italic, lowercase bold, uppercase bold, and calligraphic letters denote scalars, vectors, matrices, and sets, respectively.
The operators $(\cdot)^T$, $(\cdot)^H$, $(\cdot)^{-1}$ take the transpose, conjugate transpose, and inverse of a matrix, respectively.
$\nabla f$ represents the gradient of a function $f$.
$\mathcal{CN}(0,1)$ is the standard circularly symmetric complex Gaussian distribution.
$\mathbb{R}$ and $\mathbb{C}$ denote the real and complex fields, respectively. 
Finally, $[a_1,a_2,\cdots]^{T}$ represents a column vector, $\left\Vert\cdot\right\Vert_p$ represents the $\ell_p$-norm of a vector, 
and $\mathcal{O}(\cdot)$ means the order of arithmetic operations.

\section{System Model}\label{sec:prob}

\begin{figure}[!t]
    \centering
    \includegraphics[width=0.48\textwidth]{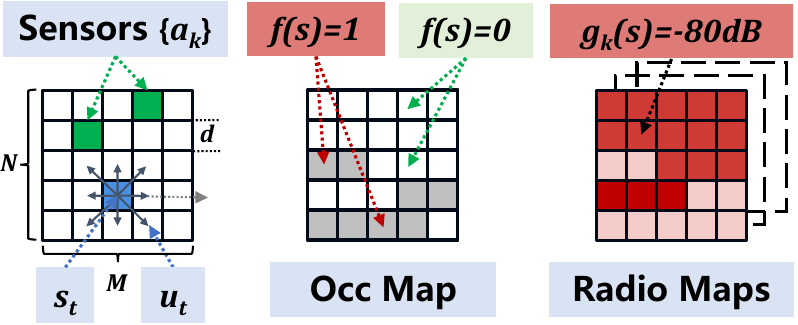} 
    \caption{System model with dual-layer maps.}
    \label{fig1} 
\end{figure}

We consider an ADG system, which consists of $1$ autonomous robot collector and $K$ sensor devices, operating in an environment with multiple obstacles.
Given a task instruction \texttt{"Collect} $\{\alpha_1,\cdots,\alpha_K\}$\,\texttt{MB data from sensors} $\{1,\cdots,K\}$\texttt{"}, the objective of ADG is to generate a sequence of robot states and executable actions accomplishing the task within the minimum time. 
The environment in which the robot operates in is described by a grid map with size $M\times N$ and grid width $d$ as shown in Fig. \ref{fig1}, with each position given by $\mathbf{s}=(i,j) \in \mathcal{G}$, where $\mathcal{G}=\{1, \ldots, M\}\times \{1, \ldots, N\} $. 

Our ROP leverages two layers of maps, i.e., an occupancy map $f$, and $K$ radio maps $\{g_k\}$, to enable accurate mobility-time and data-amount estimation.
Accordingly, we define occupancy map as $f(\mathbf{s})=1$ if the grid contains obstacle or is outside map; and $f(\mathbf{s})=0$ otherwise. 
The radio map $g_k$ is a function that maps the robot location $\mathbf{s}$ and the $k$-th sensor location $\mathbf{a}_k$ to the corresponding signal attenuation as $g_k(\mathbf{s},\mathbf{a}_k)$, or $g_k(\mathbf{s})$ for short. 
The task is divided into $T$ steps $\mathcal{T}=\{1,\cdots,T\}$. 
Given the current state $\mathbf{s}_{t}$ and action $\mathbf{u}_{t}$, 
the trajectories $\{\mathbf{s}_{t+1},\mathbf{s}_{t+2},\cdots,\}$ should satisfy the state evolution
$
\mathbf{s}_{t+1}=\mathbf{s}_{t}+\mathbf{u}_{t},~\forall t\in\mathcal{T},
$
where action available at each state satisfies $\mathbf{u}_t\in \{-1, 0, 1\}^2$.
Furthermore, the robot is not allowed to collide with any obstacle, which gives 
$f(\mathbf{s}_{t})\neq 1,\forall t\in\mathcal{T}$.

We consider two robot behaviors, i.e., moving or gathering. 
If $\mathbf{u}_t\neq(0,0)$, the robot moves from $\mathbf{s}_t$ to $\mathbf{s}_{t+1}$, which will cost a mobility time of $d\|\mathbf{u}_t\|_2/\eta$, where $\eta$ is the robot speed. 
If $\mathbf{u}_t=(0,0)$, the robot will stop at $\mathbf{s}_t$ and collect data from the $k$-th sensor for a duration of $\tau_{k,t}$.
Accordingly, the data rate is 
$R_{k,t}(\mathbf{s}_t)=B_k\mathrm{log}_2(1+\frac{g_k(\mathbf{s}_t)p_{k}}{\sigma^2})$ \cite{wang2019backscatter,ji2024robotic}, where $p_{k}$ and $B_k$ are the transmit power and bandwidth of the $k$-th sensor, respectively, and $\sigma^2$ is the power of complex Gaussian noise. 

Based on the above, the ADG task is written as 
\begin{subequations}
    \begin{align}
    \mathsf{P}:
    \min \limits_{\{\mathbf{s}_{t}, \mathbf{u}_{t}\},\{\tau_{k,t}\},T}~~&
\sum_{t=1}^T\frac{d\|\mathbf{u}_t\|_2}{\eta}
+\sum_{t=1}^T\sum_{k=1}^K\tau_{k,t} \label{time} \\
    \text { s.t. }~~~~~&
    \sum_{t=1}^T\tau_{k,t}R_{k,t}(\mathbf{s}_{t})\geq \alpha_k, \, \forall k,  \label{rm}
    \\
    &\mathbf{s}_{t+1}=\mathbf{s}_{t}+\mathbf{u}_{t}, \, \forall t\in\mathcal{T}, \label{evolve}
    \\
    &f(\mathbf{s}_{t})\neq 1, \, \forall t\in\mathcal{T}. \label{om}
    \\
    &\mathbf{s}_t \in \{1, \ldots, N\}^2, \, \forall t\in\mathcal{T} \label{s}
    \\
    &\mathbf{u}_t\in \{-1, 0, 1\}^2,  \, \forall t\in\mathcal{T} \label{u}
        \\
    &\|\mathbf{u}_t\|_2\tau_{k,t}=0, \, \forall k,t, 
    \\    
    &\mathbf{s}_1=\mathbf{s}_T=\mathbf{z},
    \end{align}
\end{subequations}
where \eqref{time} is the operation time (including moving and data collection) and \eqref{rm} guarantees the data uploading requirement of the $k$-th sensor, and $\mathbf{z}$ represents the starting point and the desired final state of the ADG task.

Problem $\mathsf{P}$ is challenging due to the high dimensional search space over $M \times N \times T$ and the nonlinear coupling between $\{\tau_{k,t}\}$ and $\{\mathbf{s}_{t},\mathbf{u}_{t}\}$. 
Existing methods either ignore constraint \eqref{om} \cite{2024optimaltrajectory,2021Radiomap,2025jointtrajectory,hu2025radiomapenabled3dtrajectory}, or simplify $g_k$ in \eqref{rm} \cite{Wu2024VoroNav,wang2019backscatter,Pop2024,Xia2025WSN}, resulting in ineffective solution in obstacle-rich environments.

\section{Memory Augmented Graph Optimization}\label{sec:method}

\begin{figure}[!t]
    \centering
    \includegraphics[width=0.48\textwidth]{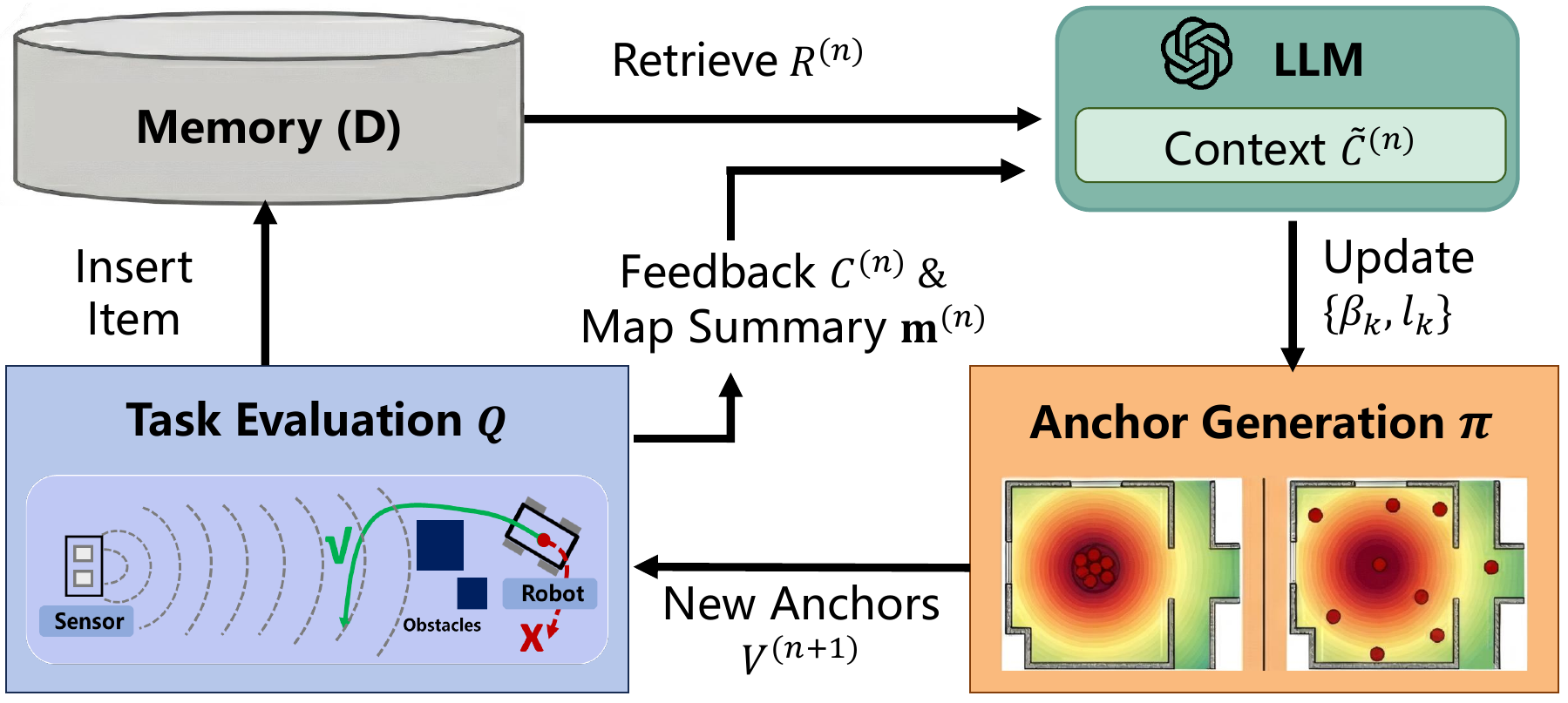}
    \caption{Proposed MGO method for solving the ROP problem.}
    \label{fig3}
\end{figure}

The proposed MGO is an iteration between anchor generation and task evaluation as shown in Fig.~\ref{fig3}. Below we first derive the transformation from grid to graph optimization, and then convert static to evolving graph optimization.

\subsection{Graph-Based Problem Transformation}\label{subsec:map2graph}

To reduce the dimension of \(\mathsf{P}\), we transform the grid workspace $\mathcal{G}$ into a compressed anchor graph by selecting $V$ anchor positions \(\{\mathbf{x}_1,\cdots,\mathbf{x}_V\}\), where each \(\mathbf{x}_i\in\mathcal{G}\)
corresponds to a grid location.
As such, the workspace is transformed from a dense grid map into a sparser graph \((\mathcal{V},\mathcal{E})\), where
\(\mathcal{V}=\{1,\cdots,V\}\) is the set of anchors and \(\mathcal{E}\) is the set of directed edges representing paths. 
The path length matrix is defined as \(\mathbf{E}\in\mathbb{R}^{V\times V}_+\), with element \(E_{m,j}\) representing the collision-free
shortest-path distance from anchor \(m\) to anchor \(j\). 
This \(E_{m,j}\) can be obtained by solving
\begin{align}
\min \limits_{\{\mathbf{s}_{t}, \mathbf{u}_{t},H\}}~~&
\sum_{t=1}^Hd\|\mathbf{u}_t\|_2, \quad \text { s.t. }~\eqref{evolve}, \eqref{om}, \eqref{s}, \eqref{u}, \nonumber
\\
&
\mathbf{s}_1=\mathbf{x}_m, \ \mathbf{s}_H=\mathbf{x}_j, \label{Dijkstra}
\end{align}
using Dijkstra on occupancy map \(f\).
Then \(E_{m,j}=\sum_{t=1}^{H^*}d\|\mathbf{u}_t^*\|_2\), where \(\{\mathbf{s}_{t}^*, \mathbf{u}_{t}^*,H^*\}\) is the optimal solution to
\eqref{Dijkstra}. If Dijkstra fails to find a path, we set \(E_{m,j}=+\infty\).
This procedure is written as \(E_{m,j}=\mathsf{Dijkstra}(m,j,f)\).

Given anchors \(\mathcal{V}\) and distances \(\mathbf{E}\),
we model the robot movement by the selection variable \(\mathbf{v}=[v_1,\cdots,v_V]^{T}\in\{0,1\}^V\),
where \(v_i=1\) if anchor \(i\) appears in the path and \(v_i=0\) otherwise.
We further define a matrix \(\mathbf{W}\in\{0,1\}^{V\times V}\), with \(W_{i,j}=1\) if the path goes from anchor \(i\) to anchor \(j\)
and \(0\) otherwise. Therefore, 
the feasible set of $\mathbf{W}\in\mathcal{W}$ is given by 
\begin{align}
\mathcal{W}=&
\Big\{\mathbf{W}\in\mathcal{W}_0:
W_{i,j}\in\{0,1\},~\forall i,j,~~W_{i,i}=0,~\forall i, \nonumber
\\
&
\quad \quad \quad \quad \quad
\sum_{j=1}^VW_{i,j}=\sum_{j=1}^VW_{j,i}=v_i,~\forall i
\Big\}, \label{degree}
\end{align}
where $\mathcal{W}_0$ denotes subtour elimination set \cite{wang2019backscatter}.
Based on the above, \(\mathsf{P}\) is converted into the following bilevel optimization:
\begin{align}
\mathsf{Q}:
&\mathop{\mathrm{min}}_{\mathbf{v}}~
\varphi_{1}(\mathbf{v}) + \varphi_2(\mathbf{v}) \nonumber
\\\mathrm{s.t.}~&
\varphi_{1}(\mathbf{v})=\min_{
\mathbf{W},\{\lambda_m\}
} \left\{
\frac{\mathrm{Tr}(\mathbf{E}^{T}\mathbf{W})}{\eta}
: \mathbf{W}\in\mathcal{W}
\right\}, \nonumber
\\
&
\varphi_{2}(\mathbf{v})=\min_{
\{\tau_{i,k}\}}
\Big\{
\sum_{i=1}^V\sum_{k=1}^K\tau_{i,k}:
\sum_{i=1}^VR_{i,k}\tau_{i,k}\geq \alpha_k,~\forall k,
\nonumber\\
&\quad\quad\quad\quad\quad\quad\
(1-v_i)\tau_{i,k}=0,~\tau_{i,k}\geq0,~\forall i,k
\Big\}, \nonumber
\\
&v_{1}=1,~v_{i}\in\{0,1\},~\forall i,
\end{align}
where \(R_{i,k}=B_k\mathrm{log}_2\!\left(1+\frac{g_k(\mathbf{x}_i)p_{k}}{\sigma^2}\right)\) is the data rate of sensor \(k\) at anchor \(i\),
computed from radio map \(g_k\), and \(\tau_{i,k}\) denotes the communication time. 

\begin{proposition}
\(\mathsf{Q}\) and \(\mathsf{P}\) are equivalent if the optimal \((\mathbf{s}_t^*,\mathbf{u}_t^*)\) of \(\mathsf{P}\) satisfies
\(\|\mathbf{u}_t^*\|_2\neq 0\) for any \(\mathbf{s}_t^*\notin\mathcal{V}\).
\end{proposition}

Proposition~1 holds because: (i) \(\varphi_1\) is a traveling salesman problem defining the minimum movement time connecting the selected anchors;
(ii) each element \(E_{m,j}\) in \(\mathbf{E}\) is the minimum collision-free path distance due to the optimality of Dijkstra; and (iii) \(\varphi_2\) defines the minimum communication time given any \(\mathbf{v}\).
Problem \(\mathsf{Q}\) is a bilevel optimization, where the high-level optimization of \(\varphi_1(\mathbf{v})\) can be solved by integer programming and the low-level optimization of \(\varphi_2(\mathbf{v})\) can be solved by convex programming, respectively.

\subsection{Memory-Augmented Anchor Generation}\label{subsec:III-B}

Based on the result in Section III-A, the remaining problem becomes finding the minimum-size $\mathcal{V}^*$ satisfying the condition in Proposition~1.
This is crucial since sparser anchors may lead to violation of Proposition~1 while denser anchors incurs excessive computation overheads. To this end, the anchor evolution needs to be integrated with the task evaluation, resulting in the following iterative procedure:
\begin{align}
    \mathcal{V}^{[0]} \stackrel{\mathsf{Q}^{[0]}}{\longrightarrow}  
    \mathcal{C}^{[0]}
    \stackrel{\pi^{[1]}}{\longrightarrow} 
    \mathcal{V}^{[1]}
    \stackrel{\mathsf{Q}^{[1]}}{\longrightarrow} 
        \mathcal{C}^{[1]}
    \stackrel{\pi^{[2]}}{\longrightarrow} 
    \mathcal{V}^{[2]}
    \stackrel{\mathsf{Q}^{[2]}}{\longrightarrow} 
    \cdots, \label{5}
\end{align}
where $\mathcal{C}^{[n]}=\{\mathbf{v}^{*},\varphi_1^*+\varphi_2^*,\mathcal{L}^*\}$ is the feedback from solving $\mathsf{Q}^{[n]}$, with $(\mathbf{v}^{*},\varphi_1^*+\varphi_2^*)$ being the optimal solution and optimal value to $\mathsf{Q}^{[n]}$, and $\mathcal{L}^*$ being the log context associated with the solving process of $\mathsf{Q}^{[n]}$, respectively.
This graph evolution enables us to optimize the right graph problem $\mathsf{Q}^*$ rather than seeking the right solution to an improper $\mathsf{Q}'$.
The associated complexity is $\mathcal{O}\!\left(\mathcal{I}\left(V^{2}2^{V}+(VK)^{3.5}\right)\right)$, where \(\mathcal{I}\) is the number of iterations.

The bottleneck to implement \eqref{5} is how to design anchor generation policy $\pi^{[n+1]}:
\mathcal{C}^{[n]}\rightarrow \mathcal{V}^{[n+1]}
$. 
This is non-trivial since the input $\mathcal{C}^{[n]}$ involves natural languages $\mathcal{L}^*$, and $\pi^{[n+1]}$ is an implicit function of $\mathcal{C}^{[n]}$. 
To address such language-conditioned implicit mapping, LLM is a promising tool, which can conduct optimization based on prompts~\cite{yang2023large,qu2024recursive}.
Nonetheless, directly using these LLM agents to output detailed anchor plans can raise feasibility issues.
To bridge the LLM with this domain-specific problem, we invoke an external anchor generation tool such that the LLM is tasked solely with hyperparameter tuning rather than direct generation.

Specifically, 
at the $n$-th iteration,  each sensor \(k\) produces its own candidate anchor set
\(\mathcal{V}_k^{[n+1]}\), since the \(K\) sensors have different radio maps \(\{g_k\}\). The anchor set is the union of all per-sensor anchors:
$\mathcal{V}^{[n+1]}\triangleq \bigcup_{k=1}^K \mathcal{V}_k^{[n+1]}$. 
For each sensor \(k\), we generate
\begin{align}
    \mathcal{V}_k^{[n+1]} \;=\; \pi^{[n+1]}\!\left(\mathcal{C}^{[n]}|\,\beta_k^{[n+1]},\, \ell_k^{[n+1]}\right),
    \label{Vk}
\end{align}
where \(\beta_k^{[n]}\) controls radio-feasibility filtering,
and \(\ell_k^{[n]}\) controls the minimum distance between adjacent candidates. 
The execution of \eqref{Vk} consists of three steps.
\begin{itemize}
    \item First, we compute the Voronoi nodes $\mathcal{VR}\in\mathcal{G}$ from occupancy map $f$ \cite{Wu2024VoroNav}. 
    This helps us to prune physically-infeasible positions $\mathcal{G}\setminus\mathcal{VR}$.
    \item 
    Next, we compare $g_k(\mathbf{s})$ and $\beta_k^{[n+1]}$ for all $\mathbf{s}\in\mathcal{VR}$, removing those $g_k(\mathbf{s})< \beta_k^{[n+1]}$. This helps us to prune radio-infeasible positions. 
    \item 
    Finally, we select the top-$V_k$ anchors with highest radio strength for sensor $k$, under the inter-anchor distance constraints $\|\mathbf{x}_i-\mathbf{x}_j\|_2\geq \ell_k^{[n+1]}$.
\end{itemize}
For the above procedure, steps 2 and 3 are controlled by the hyperparameters \((\beta_k^{[n+1]},\ell_k^{[n+1]})\), and we adapt them using  LLM reasoning, with augmentation by historical memory.

Specifically, we adopt the retrieval augmented generation (RAG) \cite{li2026memory} that pushes parameter contexts into a vector database $\mathcal{D}$ and fetch a coarse parameter setting that roughly fits the current scene. 
To facilitate such mapping, we define the map summary vector
$\mathbf{m} \triangleq [\rho_{f}, \rho_{g,1},\cdots,\rho_{g,K}]^T$,
where \(\rho_{f}\) is the obstacle occupancy ratio in $f$ and \(\rho_{g,k}\) is the fraction of grids whose radio quality for sensor \(k\) exceeds the threshold.
During memorization, we verify the task time by varying the hyper-parameters within their value limits.
Then we test these parameter settings in randomized scenarios, and store the best pairs of 
$(\{(\beta_k^{(i)},\ell_k^{(i)})\}_{k=1}^K,\{\mathbf{m}^{(i)},\mathcal{C}^{(i)}\})$ into $\mathcal{D}$.

Conditioned on $\mathcal{D}$, the hyperparameter optimization problem is converted into a memory-based question-answering problem, where the system needs to answer question ``what is the best hyperparameter for this map and configuration'' via memory retrieval of $\mathcal{D}$. 
Specifically, given the prompt $\mathcal{C}^{[n]}$ and map vector $\mathbf{m}^{[n]}$, we first retrieve top-\(H\) memories
\(\mathcal{R}^{(n)}=\mathrm{Retrieve}(
\mathcal{C}^{[n]},\mathbf{m}^{[n]}|\mathcal{D})\), which provide structured records of past hyperparameter updates under similar map summaries.
Then, we augment the hyperparemter using LLM
\begin{align}
\Big(\{\beta_{k}^{(n+1)}\},\ \{\ell_k^{(n+1)}\}\Big)
~\leftarrow~
\mathrm{LLM}\big(\mathcal{C}^{(n)},\mathbf{m}^{(n)},\mathcal{R}^{(n)}\big).
\label{eq:llm_propose}
\end{align}
Given the updated hyperparameters \(\{(\beta_k^{(n+1)},\ell_k^{(n+1)})\}\), we regenerate anchors for each sensor using \eqref{Vk}, and the process continues with solving $\mathsf{Q}^{(n+1)}$.
Note that the database \(\mathcal{D}\) is accumulated as $n$ increases.

\begin{figure*}[!t]
    \centering
    \begin{subfigure}[b]{0.18\textwidth}
        \centering
        \includegraphics[width=\linewidth]{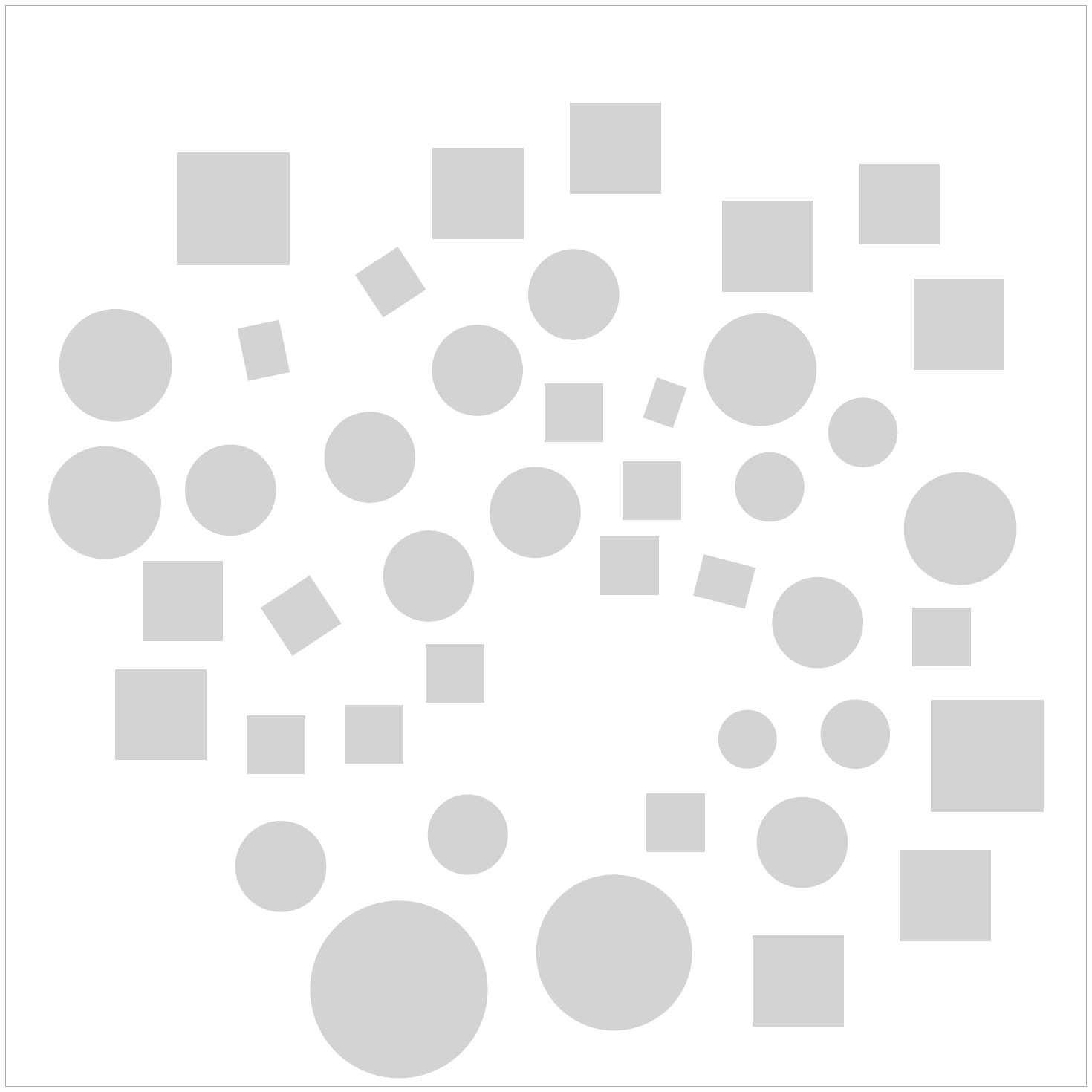}
        \caption{Map setup.}
    \end{subfigure}
    \hfill
    \begin{subfigure}[b]{0.18\textwidth}
        \centering
        \includegraphics[width=\linewidth]{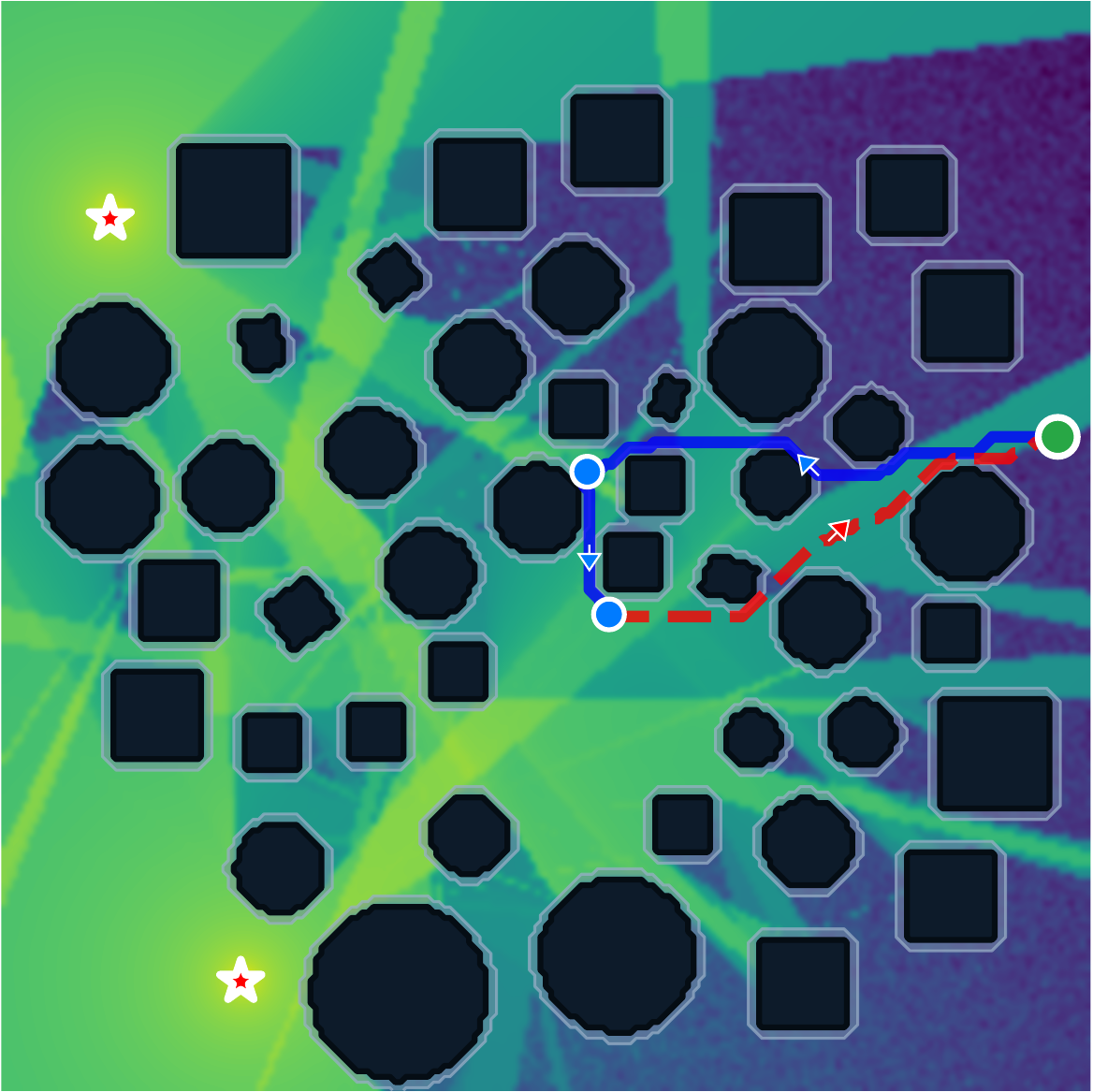}
        \caption{ROP.}
    \end{subfigure}
    \hfill
    \begin{subfigure}[b]{0.18\textwidth}
        \centering
        \includegraphics[width=\linewidth]{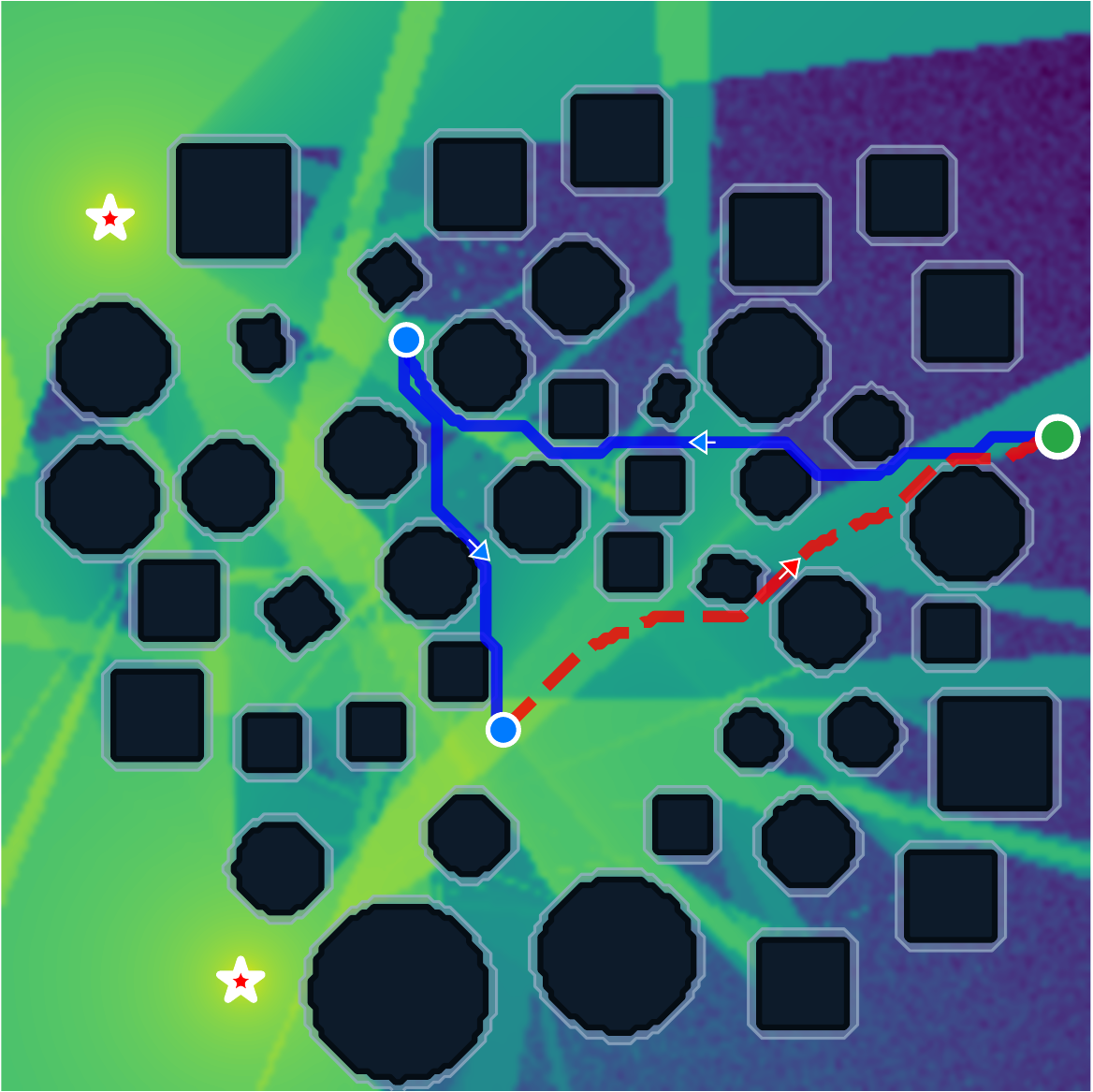}
        \caption{RadioPlan.}
    \end{subfigure}
    \hfill
    \begin{subfigure}[b]{0.18\textwidth}
        \centering
        \includegraphics[width=\linewidth]{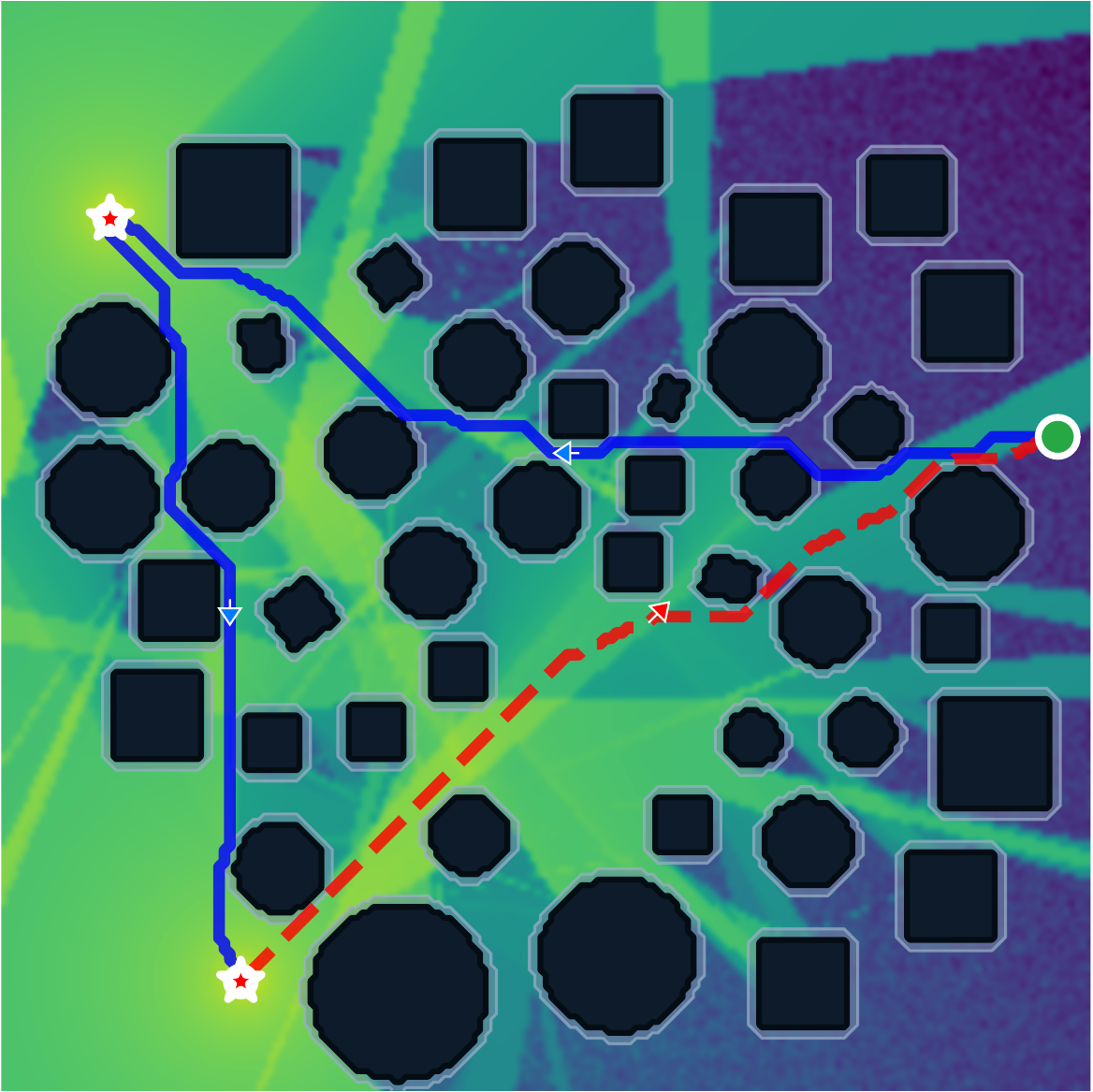}
        \caption{OccPlan.}
    \end{subfigure}
    \hfill
    \begin{subfigure}[b]{0.18\textwidth}
        \centering
        \includegraphics[width=\linewidth]{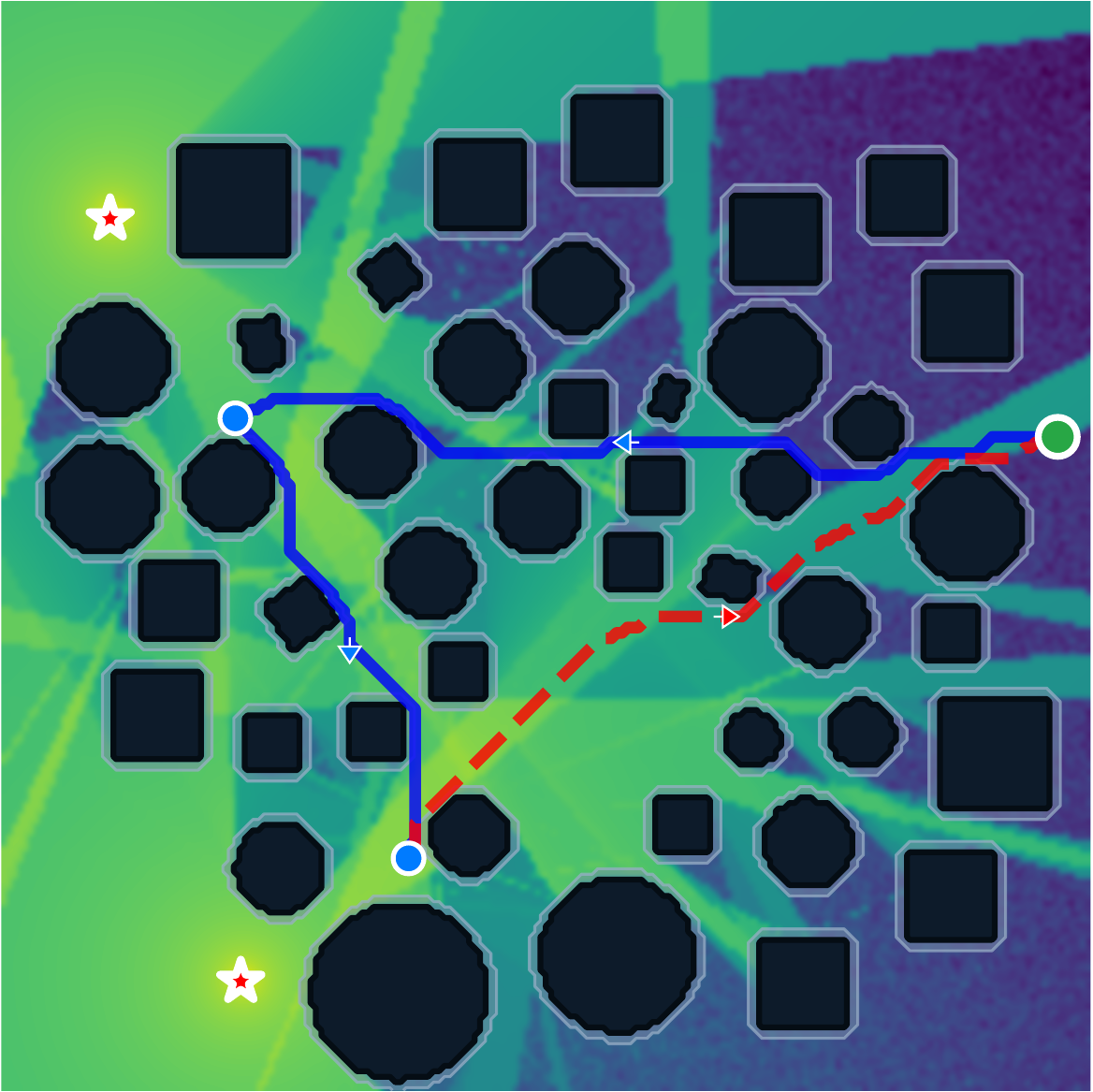}
        \caption{VoronoiPlan.}
    \end{subfigure}
    \caption{Trajectories of different schemes under \(K=2\) in outdoor unstructured scenarios:
(a) Occupancy map; (b) ROP; (c) RadioPlan; (d) OccPlan; (e) VoronoiPlan.
Stars denote sensors. Circles denote anchors, where the bigger one denote the start/goal anchor. Blue lines denote the outbound trajectories for data collection. Red lines denote the return trajectories after collection. Black regions denote obstacles.}
\label{fig:trajectory_k_sensors}
\end{figure*}

\begin{table*}[!t]
\centering
\caption{Quantitative Comparison of Different Methods Under Different $K$}
\label{tab:results_k_wide}
\scriptsize
\setlength{\tabcolsep}{0pt}
\begin{tabular*}{\textwidth}{@{\extracolsep{\fill}} c cccc cccc cccc cccc }
\toprule
\multirow{2.5}{*}{\textbf{$K$}} &
\multicolumn{4}{c}{\textbf{Time (s) ($\downarrow$)}} &
\multicolumn{4}{c}{\textbf{Comm. Time (s) ($\downarrow$)}} &
\multicolumn{4}{c}{\textbf{Motion Time (s) ($\downarrow$)}} &
\multicolumn{4}{c}{\textbf{ADG Eff. (MB/s) ($\uparrow$)}} \\
\cmidrule(lr){2-5} \cmidrule(lr){6-9} \cmidrule(lr){10-13} \cmidrule(lr){14-17}
&
\cellcolor{blue!5}\textbf{ROP} &
\begin{tabular}{@{}c@{}}Radio\\ Plan\end{tabular} &
\begin{tabular}{@{}c@{}}Occ\\ Plan\end{tabular} &
\begin{tabular}{@{}c@{}}Voronoi\\ Plan\end{tabular} &
\cellcolor{blue!5}\textbf{ROP} &
\begin{tabular}{@{}c@{}}Radio\\ Plan\end{tabular} &
\begin{tabular}{@{}c@{}}Occ\\ Plan\end{tabular} &
\begin{tabular}{@{}c@{}}Voronoi\\ Plan\end{tabular} &
\cellcolor{blue!5}\textbf{ROP} &
\begin{tabular}{@{}c@{}}Radio\\ Plan \end{tabular} &
\begin{tabular}{@{}c@{}}Occ\\ Plan \end{tabular} &
\begin{tabular}{@{}c@{}}Voronoi\\ Plan\end{tabular} &
\cellcolor{blue!5}\textbf{ROP} &
\begin{tabular}{@{}c@{}}Radio\\ Plan \end{tabular} &
\begin{tabular}{@{}c@{}}Occ\\ Plan \end{tabular} &
\begin{tabular}{@{}c@{}}Voronoi\\ Plan\end{tabular} \\
\midrule

1 &
\cellcolor{blue!5}\textbf{17.1} &
\begin{tabular}{@{}c@{}}19.5\\ \tiny($\uparrow$14.0\%)\end{tabular} &
\begin{tabular}{@{}c@{}}22.4\\ \tiny($\uparrow$31.0\%)\end{tabular} &
\begin{tabular}{@{}c@{}}20.9\\ \tiny($\uparrow$22.2\%)\end{tabular} &
\cellcolor{blue!5}\textbf{5.1} &
\begin{tabular}{@{}c@{}}4.8\\ \tiny($\downarrow$5.9\%)\end{tabular} &
\begin{tabular}{@{}c@{}}4.3\\ \tiny($\downarrow$15.7\%)\end{tabular} &
\begin{tabular}{@{}c@{}}4.6\\ \tiny($\downarrow$9.8\%)\end{tabular} &
\cellcolor{blue!5}\textbf{12.0} &
\begin{tabular}{@{}c@{}}14.7\\ \tiny($\uparrow$22.5\%)\end{tabular} &
\begin{tabular}{@{}c@{}}18.1\\ \tiny($\uparrow$50.8\%)\end{tabular} &
\begin{tabular}{@{}c@{}}16.3\\ \tiny($\uparrow$35.8\%)\end{tabular} &
\cellcolor{blue!5}\textbf{5.85} &
\begin{tabular}{@{}c@{}}5.13\\ \tiny($\downarrow$12.3\%)\end{tabular} &
\begin{tabular}{@{}c@{}}4.46\\ \tiny($\downarrow$23.8\%)\end{tabular} &
\begin{tabular}{@{}c@{}}4.78\\ \tiny($\downarrow$18.3\%)\end{tabular} \\

\addlinespace[4pt]

2 &
\cellcolor{blue!5}\textbf{31.87} &
\begin{tabular}{@{}c@{}}35.41\\ \tiny($\uparrow$11.1\%)\end{tabular} &
\begin{tabular}{@{}c@{}}41.3\\ \tiny($\uparrow$29.6\%)\end{tabular} &
\begin{tabular}{@{}c@{}}37.5\\ \tiny($\uparrow$17.7\%)\end{tabular} &
\cellcolor{blue!5}\textbf{10.47} &
\begin{tabular}{@{}c@{}}9.81\\ \tiny($\downarrow$6.3\%)\end{tabular} &
\begin{tabular}{@{}c@{}}8.6\\ \tiny($\downarrow$17.9\%)\end{tabular} &
\begin{tabular}{@{}c@{}}9.2\\ \tiny($\downarrow$12.1\%)\end{tabular} &
\cellcolor{blue!5}\textbf{21.4} &
\begin{tabular}{@{}c@{}}25.6\\ \tiny($\uparrow$19.6\%)\end{tabular} &
\begin{tabular}{@{}c@{}}32.7\\ \tiny($\uparrow$52.8\%)\end{tabular} &
\begin{tabular}{@{}c@{}}28.3\\ \tiny($\uparrow$32.2\%)\end{tabular} &
\cellcolor{blue!5}\textbf{6.28} &
\begin{tabular}{@{}c@{}}5.65\\ \tiny($\downarrow$10.0\%)\end{tabular} &
\begin{tabular}{@{}c@{}}4.84\\ \tiny($\downarrow$22.9\%)\end{tabular} &
\begin{tabular}{@{}c@{}}5.33\\ \tiny($\downarrow$15.1\%)\end{tabular} \\

\addlinespace[4pt]

3 &
\cellcolor{blue!5}\textbf{57.3} &
\begin{tabular}{@{}c@{}}59.7\\ \tiny($\uparrow$4.2\%)\end{tabular} &
\begin{tabular}{@{}c@{}}63.4\\ \tiny($\uparrow$10.6\%)\end{tabular} &
\begin{tabular}{@{}c@{}}60.6\\ \tiny($\uparrow$5.8\%)\end{tabular} &
\cellcolor{blue!5}\textbf{16.2} &
\begin{tabular}{@{}c@{}}14.5\\ \tiny($\downarrow$10.5\%)\end{tabular} &
\begin{tabular}{@{}c@{}}13.3\\ \tiny($\downarrow$17.9\%)\end{tabular} &
\begin{tabular}{@{}c@{}}13.9\\ \tiny($\downarrow$14.2\%)\end{tabular} &
\cellcolor{blue!5}\textbf{41.1} &
\begin{tabular}{@{}c@{}}45.2\\ \tiny($\uparrow$10.0\%)\end{tabular} &
\begin{tabular}{@{}c@{}}50.1\\ \tiny($\uparrow$21.9\%)\end{tabular} &
\begin{tabular}{@{}c@{}}46.7\\ \tiny($\uparrow$13.6\%)\end{tabular} &
\cellcolor{blue!5}\textbf{5.24} &
\begin{tabular}{@{}c@{}}5.03\\ \tiny($\downarrow$4.0\%)\end{tabular} &
\begin{tabular}{@{}c@{}}4.73\\ \tiny($\downarrow$9.7\%)\end{tabular} &
\begin{tabular}{@{}c@{}}4.95\\ \tiny($\downarrow$5.5\%)\end{tabular} \\
\bottomrule
\end{tabular*}
\end{table*}

\section{Experiments}\label{sec:results}

We implement ROP in Python and conduct evaluations on the IRSIM benchmark platform \cite{irsim}\footnote{\url{https://github.com/hanruihua/ir-sim}}. The radio map \(g_k\) is computed
using NVIDIA Sionna\footnote{\url{https://developer.nvidia.com/sionna}}. The occupancy map \(f\) is obtained using SLAM
GMapping\footnote{\url{https://github.com/ros-perception/slam_gmapping}}.
Unless otherwise specified, the sensor transmit power and bandwidth are set to
\(p_k=10\,\mathrm{mW}\) and \(B_k=1\,\mathrm{MHz}\), respectively, and the noise
power is \(\sigma^2=-60\,\mathrm{dBm}\) (corresponding to
\(-120\,\mathrm{dBm/Hz}\)) \cite{wang2019backscatter}. 
We use \texttt{GPT-4o} as the default LLM model. 
All quantitative results are averaged over $50$ independent runs with randomly
generated sensor positions.
All simulations are executed on an Ubuntu workstation equipped with an Intel
Core i9-11900 CPU and an NVIDIA RTX 4090Ti. 
The iteration terminates when the objective (i.e., the total task time) remains unchanged for five consecutive iterations.

\begin{figure}[!t]
  \begin{subfigure}[t]{0.24\textwidth}
    \centering
      \includegraphics[width=\linewidth]{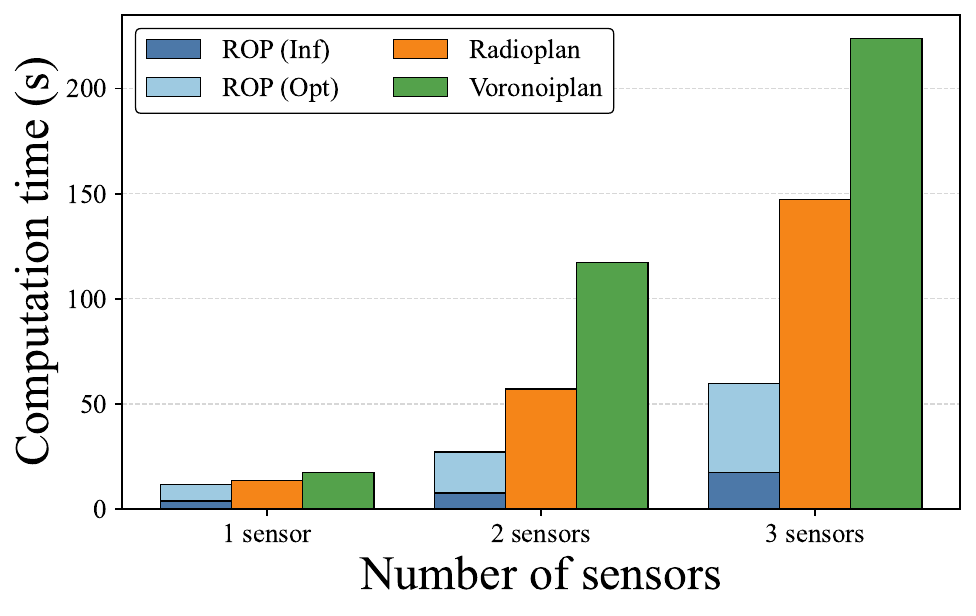} 
      \caption{Computation time.}
  \end{subfigure}
    \hfill 
\begin{subfigure}[t]{0.24\textwidth} 
    \centering
      \includegraphics[width=\linewidth]{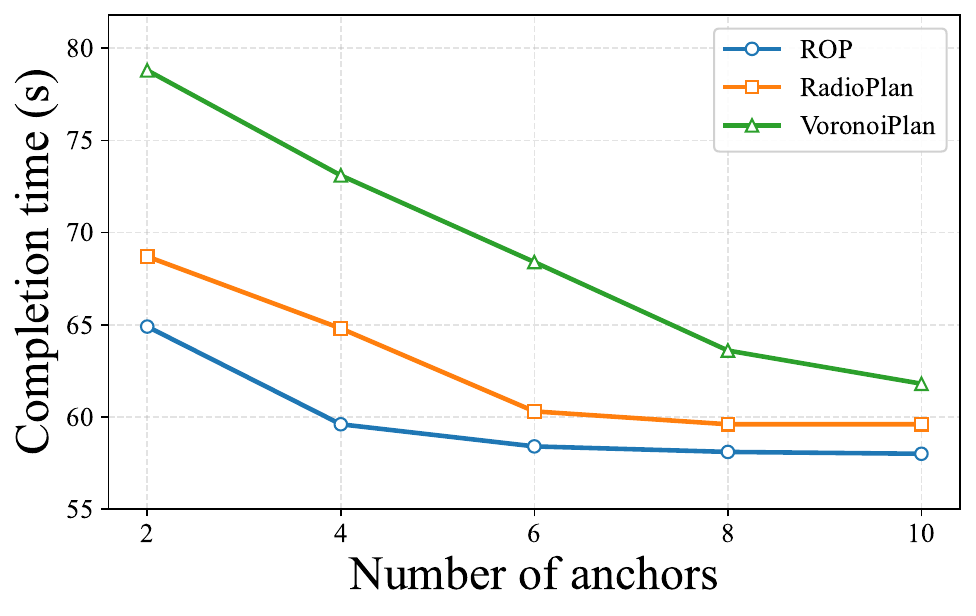}
      \caption{Completion time.}
  \end{subfigure}  
  \caption{Comparison of computation efficiency.}
  \label{fig:time}
\end{figure}

\begin{figure*}[!t]
    \centering
    \begin{subfigure}[b]{0.22\textwidth}
        \centering
        \includegraphics[width=\linewidth]{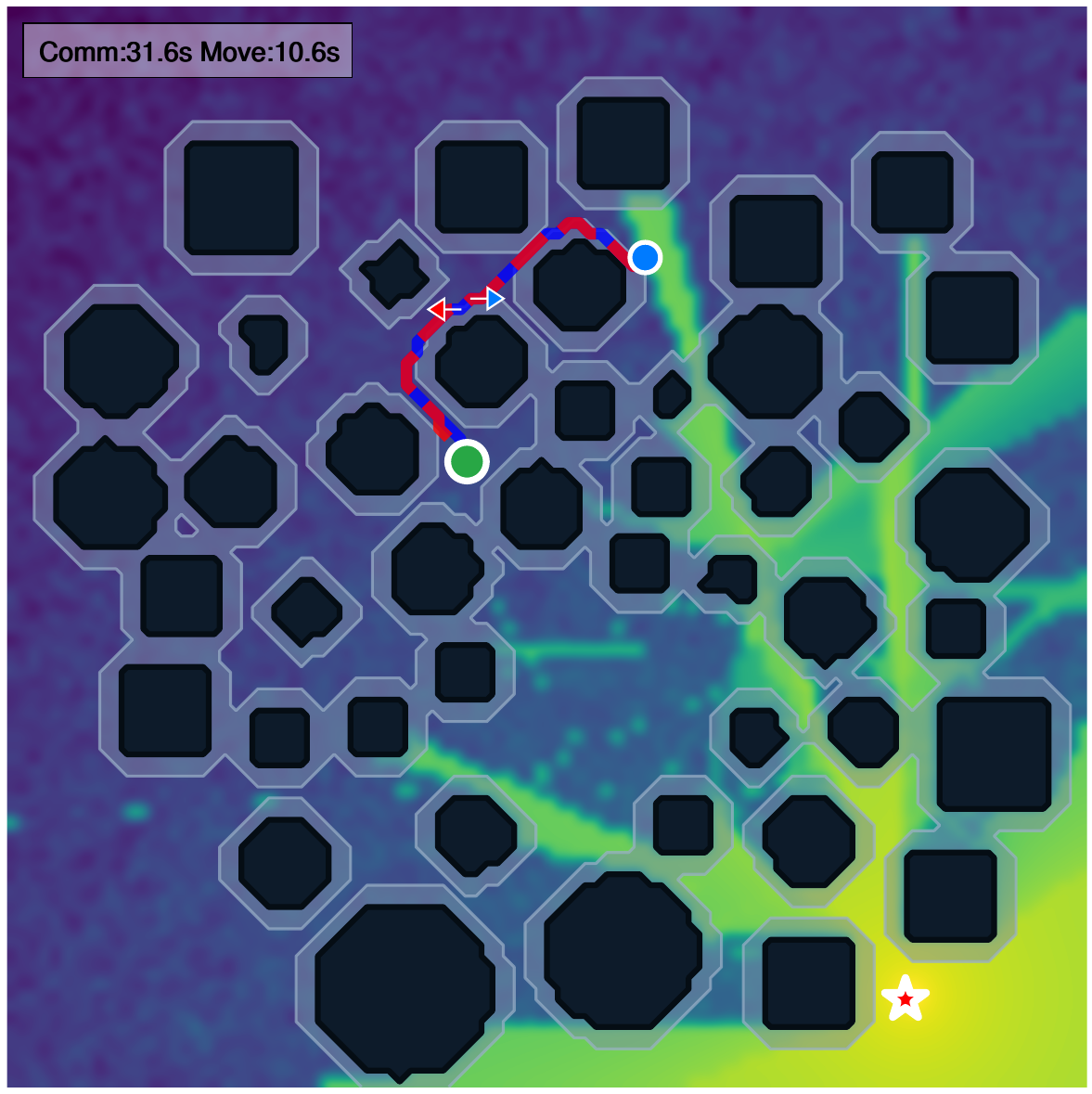}
        \caption{\footnotesize ROP.}
    \end{subfigure}
    \hfill
    \begin{subfigure}[b]{0.22\textwidth}
        \centering
        \includegraphics[width=\linewidth]{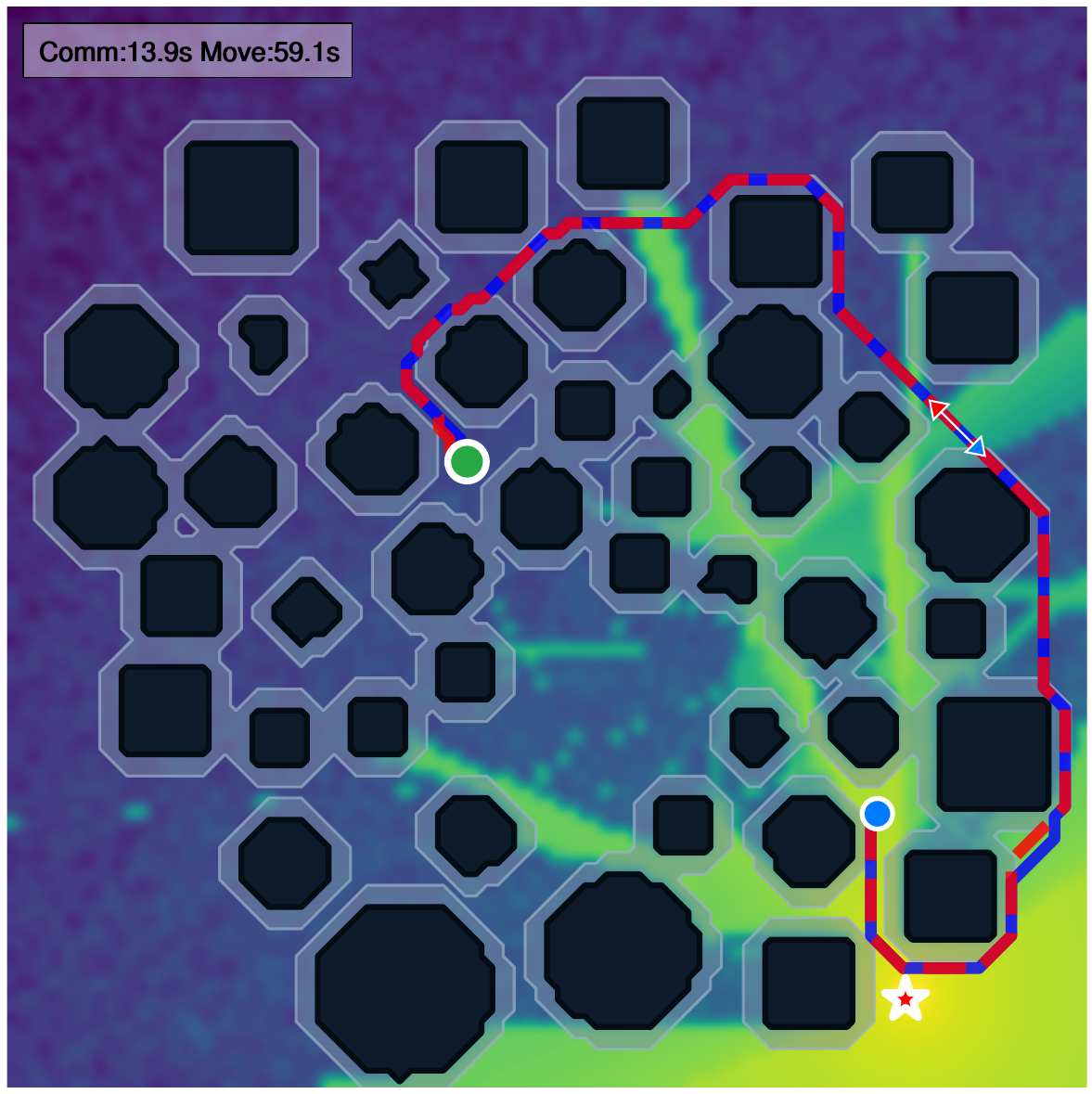}
        \caption{\footnotesize RadioPlan.}
    \end{subfigure}
    \hfill
    \begin{subfigure}[b]{0.22\textwidth}
        \centering
        \includegraphics[width=\linewidth]{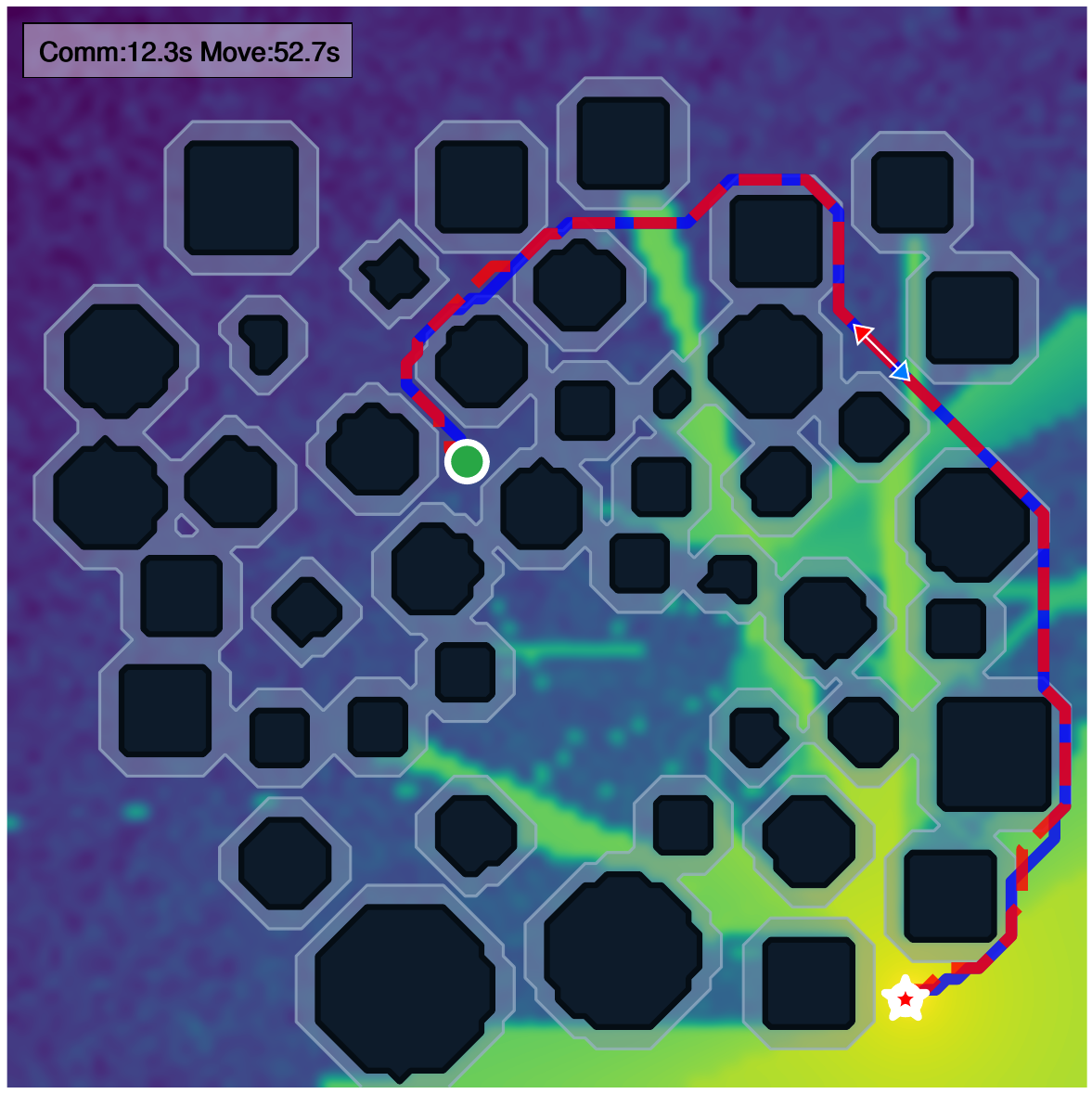}
        \caption{\footnotesize OccPlan.}
    \end{subfigure}
    \hfill
    \begin{subfigure}[b]{0.22\textwidth}
       \centering
        \includegraphics[width=\linewidth]{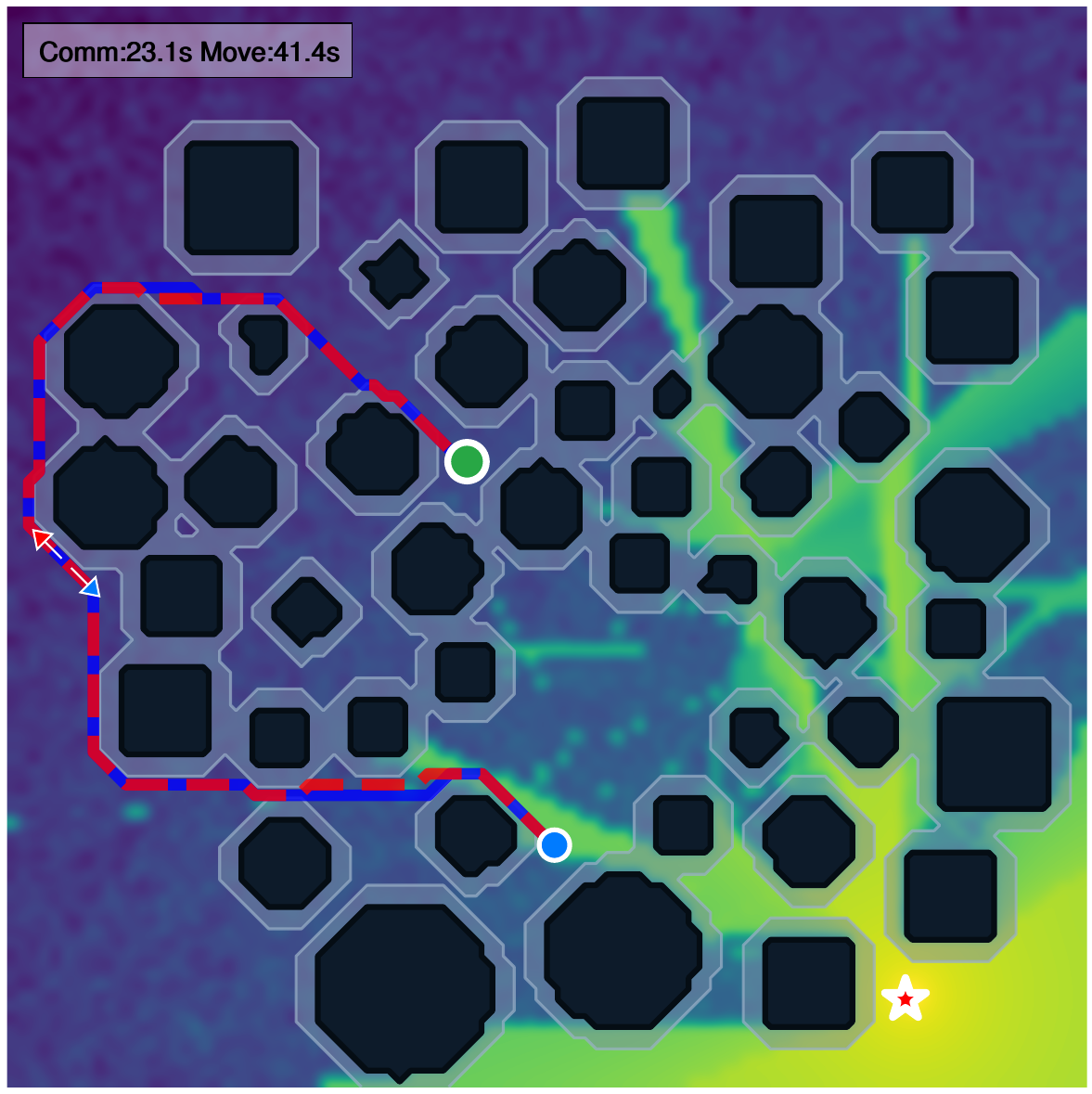}
        \caption{\footnotesize VoronoiPlan.}
    \end{subfigure}
    \\
    \begin{subfigure}[b]{0.22\textwidth}
        \centering
        \includegraphics[width=\linewidth]{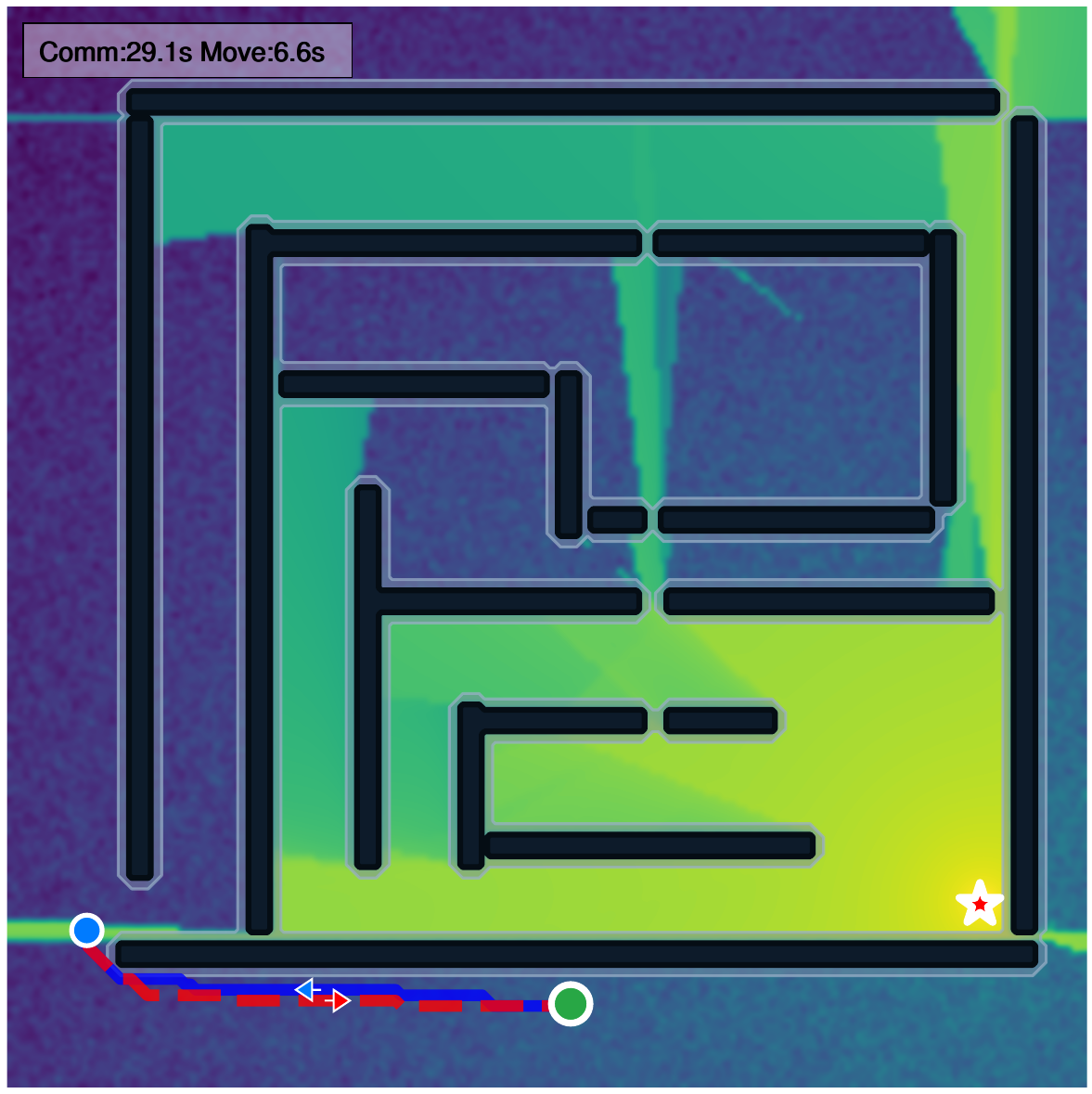}
        \caption{\footnotesize ROP.}
    \end{subfigure}
    \hfill
    \begin{subfigure}[b]{0.22\textwidth}
        \centering
        \includegraphics[width=\linewidth]{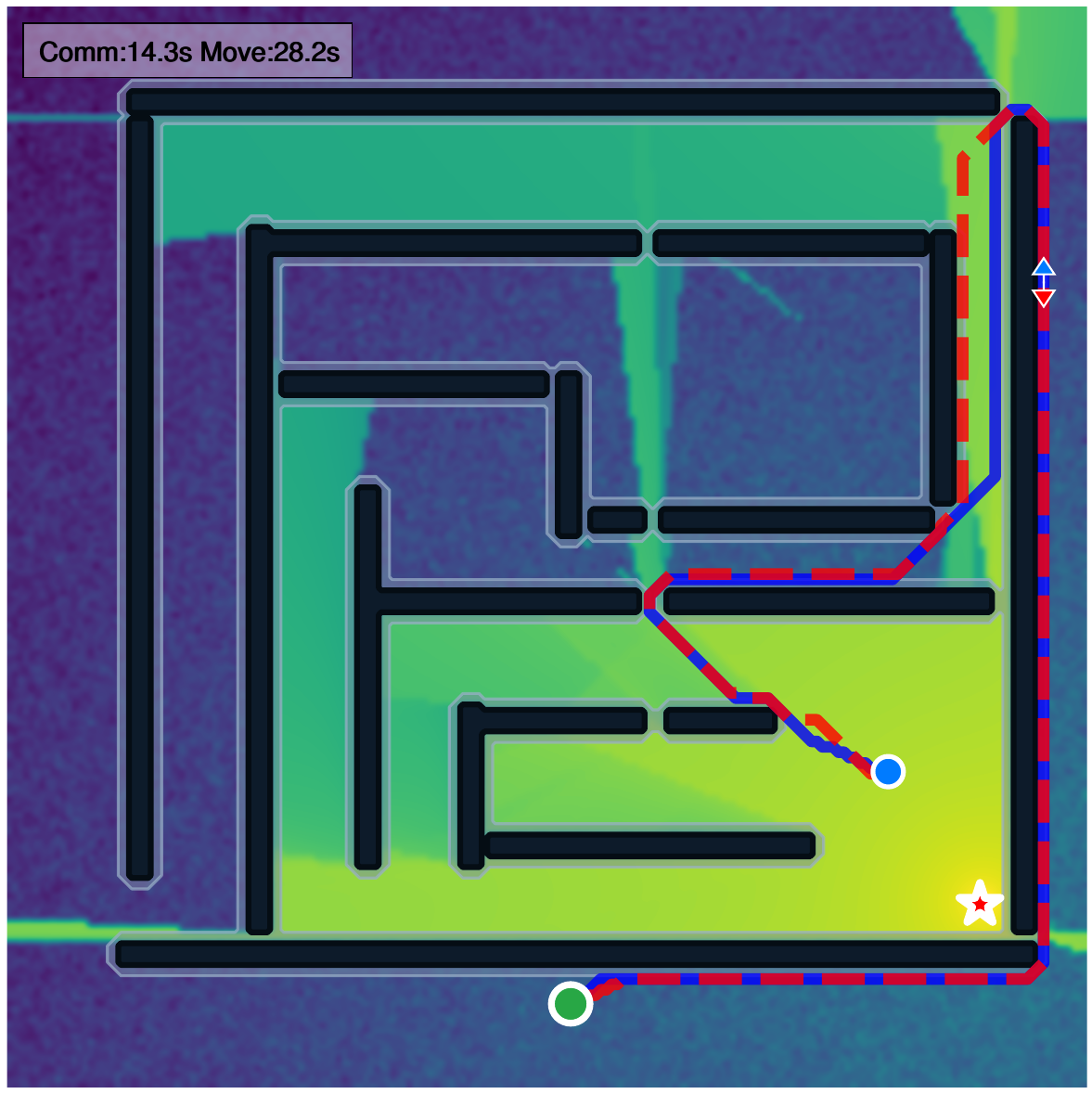}
        \caption{\footnotesize RadioPlan.}
    \end{subfigure}
    \hfill
    \begin{subfigure}[b]{0.22\textwidth}
        \centering
        \includegraphics[width=\linewidth]{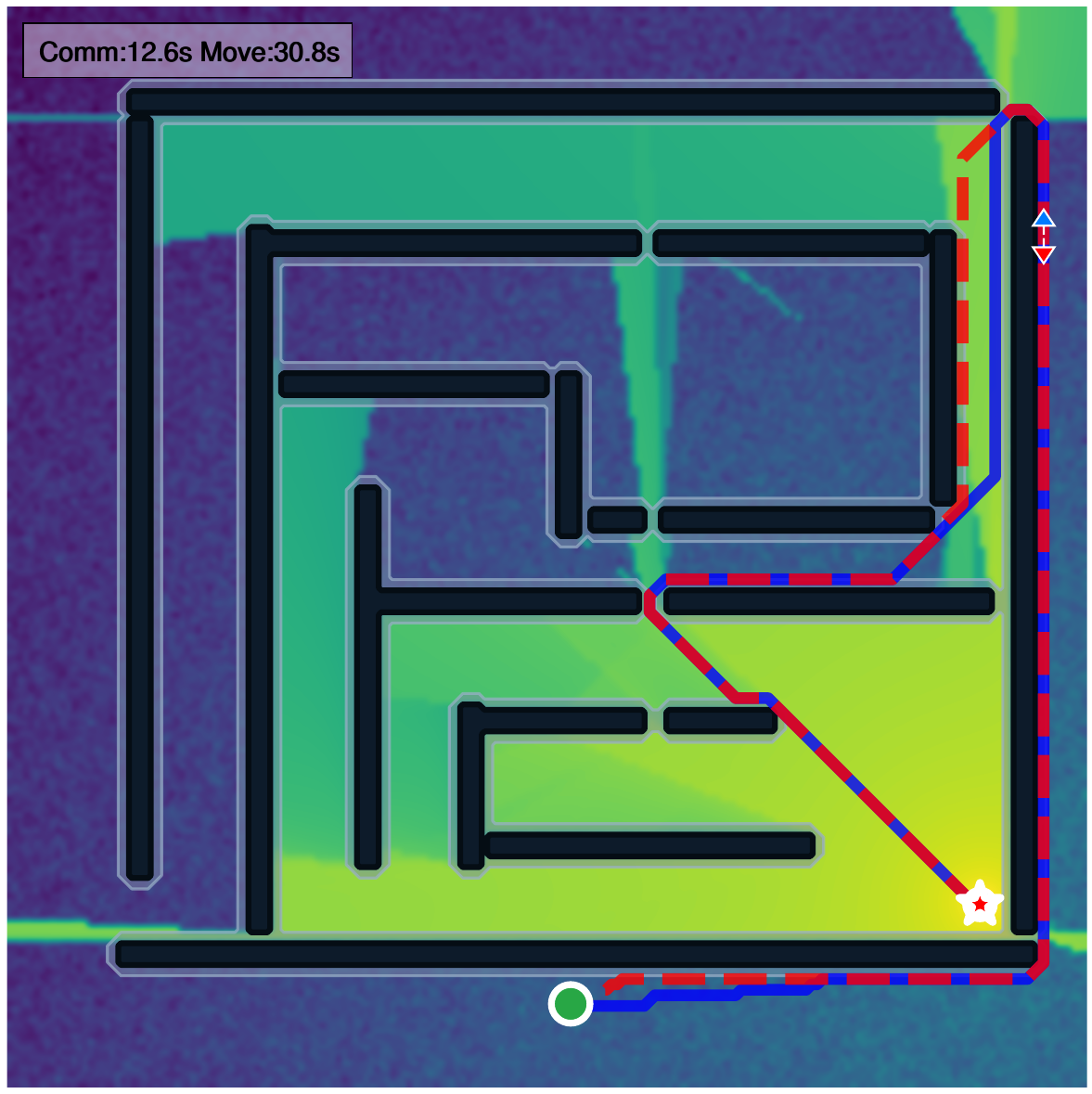}
        \caption{\footnotesize OccPlan.}
    \end{subfigure}
    \hfill
    \begin{subfigure}[b]{0.22\textwidth}
        \centering
        \includegraphics[width=\linewidth]{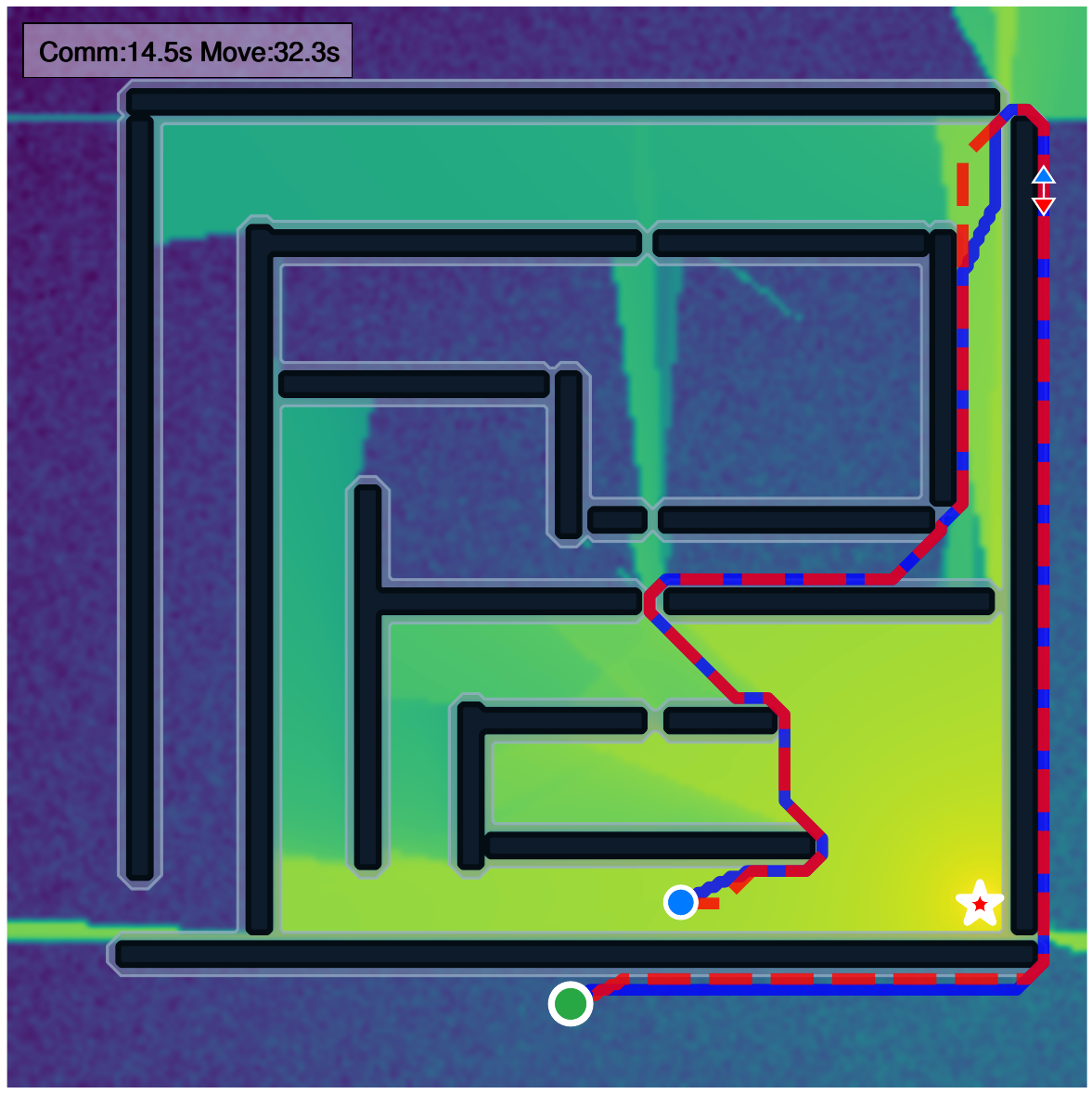}
        \caption{\footnotesize VoronoiPlan.}
    \end{subfigure}
    \caption{Trajectory profiles of different schemes in outdoor unstructured (up) and indoor structured (down) environments. }
    \label{fig:trajectory_profiles}
\end{figure*}

We compare ROP with the following baselines:
\begin{itemize}
    \item [1)] \textbf{RadioPlan}, which leverages the radio map but ignores occupancy~\cite{2025jointtrajectory}, and approximates inter-anchor distances using straight-line Euclidean metrics.
    \item [2)] \textbf{OccPlan}, which plans collision-free paths \cite{Neupan} without radio-map modeling, navigating to the sensor for data collection.
    \item [3)] \textbf{VoronoiPlan}, which adopts Voronoi graph~\cite{Wu2024VoroNav} as the anchor set.
\end{itemize}

First, Table~\ref{tab:results_k_wide} reports the quantitative results for
\(K\in\{1,2,3\}\) under the map setting in Fig.~\ref{fig:trajectory_k_sensors}a. 
ROP consistently achieves the lowest completion time and the
highest ADG efficiency. In particular, compared with other methods, ROP reduces the completion time by \(4.2\%\!\sim\!31.0\%\)  while
improving ADG efficiency by \(10.0\%\!\sim\!23.8\%\).
To gain insight into the results shown in Table~\ref{tab:results_k_wide}, Fig.~\ref{fig:trajectory_k_sensors}b--e illustrate the trajectory profiles of different schemes at $K=2$. 
By leveraging radio knowledge, ROP in Fig.~\ref{fig:trajectory_k_sensors}b identifies two anchors with LoS links to those two sensors with $\pi^{[n]}$, thereby enjoying strong radio strength. 
Meanwhile, these two anchors and the starting point form a motion-efficient circle path, as verified by task evaluator $\mathsf{Q}^{[n]}$.
RadioPlan in Fig.~\ref{fig:trajectory_k_sensors}c ignores occupancy and uses
straight-line inter-anchor distances, which underestimate the motion time caused by detours in cluttered environments.
OccPlan in Fig.~\ref{fig:trajectory_k_sensors}d ignores the radio map. 
Consequently, it tends to approach
sensors more than necessary, leading to a conservative trajectory.
VoronoiPlan in Fig.~\ref{fig:trajectory_k_sensors}e place anchors in regions with weak radio coverage, since it does not exploit the radio map when generating anchor points.
This will increasing the communication time and degrading overall efficiency.

\begin{table}[!t]
\centering
\caption{Quantitative Comparison in Various Scenes}
\label{tab:results_comparison_clean_single}
\setlength{\tabcolsep}{3pt}
\scriptsize
\resizebox{\columnwidth}{!}
{
\begin{tabular}{l c c c c c}
\toprule
Environment & Method &
\begin{tabular}{@{}c@{}}Total Time (s)\\($\downarrow$)\end{tabular} &
\begin{tabular}{@{}c@{}}Comm. (s)\\($\downarrow$)\end{tabular} &
\begin{tabular}{@{}c@{}}Mot. (s)\\($\downarrow$)\end{tabular} &
\begin{tabular}{@{}c@{}}Eff. (MB/s)\\($\uparrow$)\end{tabular} \\
\midrule
\rowcolor{blue!10}\cellcolor{white} & ROP
& \textbf{32.1} & \textbf{20.2} & \textbf{11.9} & \textbf{9.35} \\ \cmidrule{2-6}
Outdoor & RadioPlan
& 36.2 \tiny(+12.8\%) & 19.6 \tiny(-3.0\%) & 16.6 \tiny(+39.5\%) & 8.29 \tiny(-11.3\%) \\ \cmidrule{2-6}
Structured & OccPlan
& 34.7 \tiny(+8.1\%) & 19.4 \tiny(-4.0\%) & 15.3 \tiny(+28.6\%) & 8.65 \tiny(-7.5\%) \\ \cmidrule{2-6}
& VoronoiPlan
& 36.9 \tiny(+15.0\%) & 19.7 \tiny(-2.5\%) & 17.2 \tiny(+44.5\%) & 8.13 \tiny(-13.0\%) \\
\midrule
\rowcolor{blue!10}\cellcolor{white} & ROP
& \textbf{48.9} & \textbf{25.8} & \textbf{23.1} & \textbf{6.13} \\ \cmidrule{2-6}
Outdoor & RadioPlan
& 63.3 \tiny(+29.5\%) & 21.4 \tiny(-17.1\%) & 41.9 \tiny(+81.4\%) & 4.74 \tiny(-22.7\%) \\ \cmidrule{2-6}
Unstructured
& OccPlan
& 64.5 \tiny(+31.9\%) & 19.9 \tiny(-22.9\%) & 44.6 \tiny(+93.1\%) & 4.65 \tiny(-24.1\%) \\ \cmidrule{2-6}
& VoronoiPlan
& 61.6 \tiny(+26.0\%) & 23.8 \tiny(-7.8\%) & 37.8 \tiny(+63.6\%) & 4.87 \tiny(-20.6\%) \\
\midrule
\rowcolor{blue!10}\cellcolor{white} & ROP
& \textbf{54.3} & \textbf{28.9} & \textbf{25.4} & \textbf{5.52} \\ \cmidrule{2-6}
Indoor & RadioPlan
& 73.3 \tiny(+35.0\%) & 22.9 \tiny(-20.8\%) & 50.4 \tiny(+98.4\%) & 4.09 \tiny(-25.9\%) \\ \cmidrule{2-6}
Structured & OccPlan
& 77.8 \tiny(+43.3\%) & 19.6 \tiny(-32.2\%) & 58.2 \tiny(+129.1\%) & 3.86 \tiny(-30.1\%) \\ \cmidrule{2-6}
& VoronoiPlan
& 75.8 \tiny(+39.6\%) & 26.7 \tiny(-7.6\%) & 49.1 \tiny(+93.3\%) & 3.96 \tiny(-28.3\%) \\
\bottomrule
\end{tabular}
}
\end{table}

Next, Fig.~\ref{fig:time}a presents the computation runtime versus the number of sensors.
While the runtime increases with \(K\) for all methods, our ROP consistently achieves the minimum computation time.
The reason is that ROP refines anchors progressively, while RadioPlan and VoronoiPlan adopt predefined static sets, resulting in much more anchors than ROP.
Note that the completion time of ROP is also the minimum among all the simulated schemes as shown in Fig.~\ref{fig:time}b.

To assess generalization across environments, we evaluate ROP in outdoor structured, outdoor unstructured, and indoor structured scenarios. 
Results of total time, communication time, motion time, and ADG efficiency are shown in Table~II.
It can be seen that ROP is consistently the best and the gain becomes larger in more challenging scenes. 
Fig.~\ref{fig:trajectory_profiles} demonstrate the trajectory profiles of different schemes. It can be seen that strong-signal regions are sparse and separated. 
However, ROP can identify collection points that are topologically close, while still offering sufficient data rate, leading to a better mobility-communication trade-off in complex scenarios.

\begin{figure}[!t]
  \begin{subfigure}[t]{0.45\textwidth} 
    \centering
      \includegraphics[width=\linewidth]{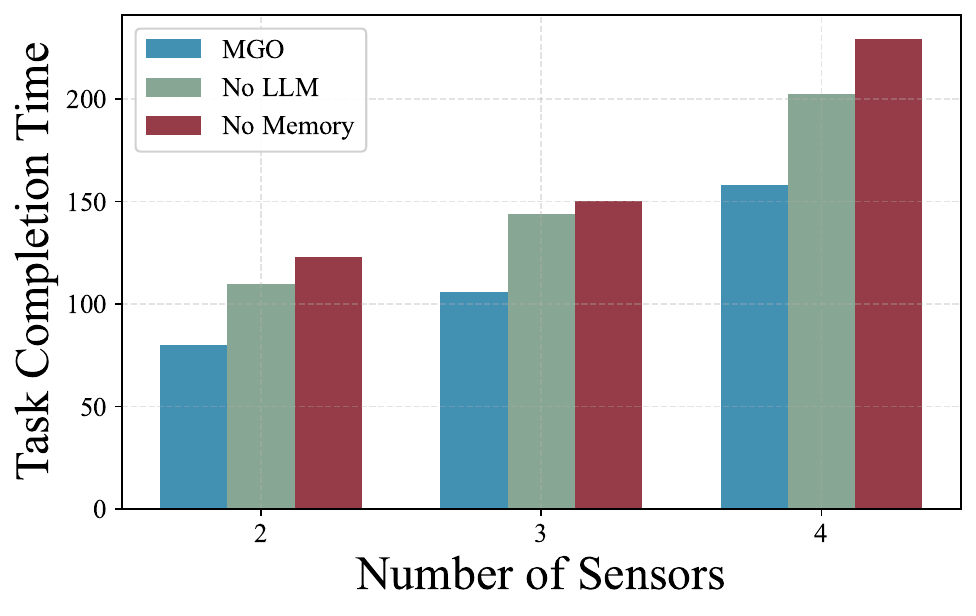}
      \caption{Task completion time versus the number of sensors.}
  \end{subfigure}
  \hfill 
  \begin{subfigure}[t]{0.45\textwidth}
    \centering
      \includegraphics[width=\linewidth]{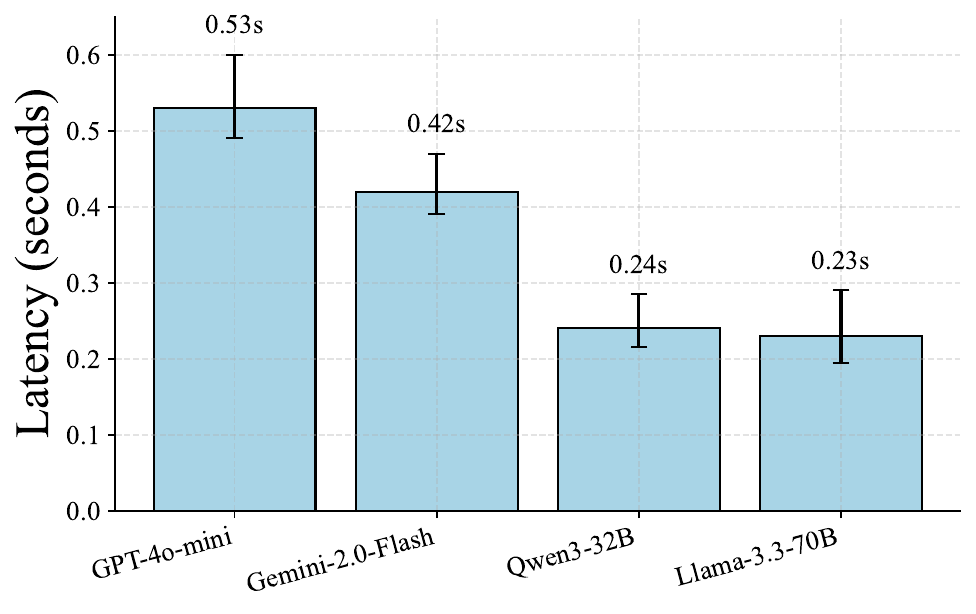} 
      \caption{Time-to-first-token under different LLMs.}
  \end{subfigure}
  \caption{Ablation studies of MGO for ROP.}
  \label{fig:MGO}
\end{figure}

Finally, Fig.~\ref{fig:MGO}a reports the task completion times of ROP with MGO, ROP without LLM, and ROP without memory, respectively. 
It can be seen that MGO consistently achieves the lowest time compared with the other two ablation schemes.
This demonstrates the necessity of leveraging both historical solver logs and the LLM commonsense reasoning for anchor evolution. 
In addition, as shown in Fig.~\ref{fig:MGO}b, the average time-to-first-token across tested models is below $0.5$\,s, indicating that LLM response latency in MGO is acceptable for real-time applications.

\section{Conclusion}\label{conclusion}

This paper presented ROP for ADG, which optimizes communication task completion under robot collision avoidance constraints. ROP leverages both radio and occupancy knowledge for trajectory designs, which can handle complex electromagnetic and physical conditions in obstacle-rich environments. 
To solve the ROP problem, MGO has been proposed, which optimizes over evolving anchor sets using chain of generation-verification based on LLM, converting optimization over high-dimensional space to optimization over compressed space. Experiments demonstrated the superiority of ROP and the enhanced computation efficiency by MGO.

\bibliographystyle{ieeetr}
\bibliography{refs}

\end{document}